\pdfoutput=1
\documentclass{article}

\usepackage[main, final]{neurips_2026}
\usepackage{sidecap}
\usepackage{wrapfig}
\usepackage{graphicx}
\usepackage{amsfonts}
\usepackage{amsthm}
\usepackage{amssymb}
\usepackage{amsmath}
\usepackage{hyperref}
\usepackage[capitalise]{cleveref}
\usepackage{multirow}
\usepackage[utf8]{inputenc}
\usepackage[T1]{fontenc}
\usepackage{url}
\usepackage{booktabs}
\usepackage{nicefrac}
\usepackage{microtype}  
\usepackage{xcolor}
\usepackage{tikz}
\usepackage{subcaption}
\usepackage{caption}
\newtheorem{theorem}{Theorem}
\usepackage{verbatim}
\usepackage{textcomp}
\newtheorem{proposition}{Proposition}
\newtheorem{lemma}{Lemma}
\usepackage{makecell}

\DeclareMathOperator*{\argmax}{arg\,max}
\DeclareMathOperator*{\cone}{cone}

\title{Unbiased First-Order Randomized Smoothing\\ for Differentiable Simulators}

\author{%
  Mathis Scheffler$^{1}$ \And
  Wilson Jallet$^{2}$ \And
  Cordelia Schmid$^{1}$ \And
  Justin Carpentier$^{1}$
}

\begin{document}

\maketitle
\footnotetext[1]{Inria and École Normale Supérieure, PSL Research University, Paris, France. Correspondence to: Mathis Scheffler \texttt{<mathis.scheffler@inria.fr>}}
\footnotetext[2]{Capital Fund Management, Paris, France. Work done while at Inria.}

\begin{abstract}
Computing informative gradients through nonsmooth physical models—such as those involving hard contact or bouncing—is a cornerstone challenge in robotics and machine learning. 
Randomized smoothing offers a principled way to obtain well-behaved surrogate gradients, yet standard first-order estimators of these smoothed gradients are biased whenever the underlying function is discontinuous. 
In this work, we show that this bias arises from neglected discontinuity contributions and derive a corrected first-order formula that eliminates it. 
When the discontinuity structure is known, we exploit it to build discontinuity-aware gradient estimators, which we instantiate for differentiable collision detection on 3D meshes. 
When it is unknown, we propose a complementary estimator that leverages classical gradients to reduce variance. 
We validate this estimator on nonsmooth trajectory optimization instances, demonstrating variance reductions of several orders of magnitude over zeroth-order baselines in the smooth regime, while remaining unbiased under discontinuities where standard first-order estimators fail.
\end{abstract}

\section{Introduction}
Gradient-based optimization is central to modern machine learning, yet many real-world objectives are nonsmooth or discontinuous, which undermines standard gradient methods. A classical remedy is \textit{randomized smoothing} \citep{nesterov2011random}: given a nonsmooth function $f$, one considers its smoothed surrogate $f_p(x) = \mathbb{E}_{\omega\sim p}\bigl[f(x+\omega)\bigr]$, whose gradient can be estimated via Monte Carlo sampling. This enables smooth optimization of nonsmooth objectives \citep{duchi2012randomizedsmoothingstochasticoptimization}, with applications in machine learning: from differentiable combinatorial solvers such as shortest paths \citep{berthet2020learning}, to certified robustness and explainability in deep learning \citep{cohen2019certifiedadversarialrobustnessrandomized,liu2020primer}.

In robotics, where differentiable simulation is a key enabler for gradient-based methods \citep{brax, dojo, werling2021, lidec2024}, phenomena such as hard contact or friction introduce severe nonsmoothness. Randomized smoothing has thus been applied to a wide range of robotics problems from trajectory optimization \citep{bundlegradient, leverasgingRS, dodifferentiable} to differentiable collision detection \citep{louisRSdiffcoal}. A key challenge is the sensitivity of downstream methods to the bias and variance of the smooth surrogate's gradient estimator \citep{ghadimi2013}. Zeroth-order estimators, which only query function values \citep{williams1992simple}, are always unbiased, but typically exhibit high variance. Trying to achieve lower variance, \citet{leverasgingRS} introduced the first-order bundled gradient estimator, an estimator based on the original function's derivative, which promises lower variance, yet \citet{dodifferentiable} show this estimator is biased on discontinuous data. This bias is not a mere theoretical concern: \citet{dodifferentiable} demonstrate, across a variety of robotics tasks, that it causes optimization to fail in practice. In the presence of such discontinuities, to maintain unbiased estimators, one is thus forced to resort to zeroth-order estimators, thereby forgoing the variance reduction that first-order information could provide.

To address this trade-off, \citet{dodifferentiable} propose the AoBG estimator, which interpolates between the zero- and first-order estimators by minimizing empirical variance subject to an accuracy constraint, partially mitigating the bias issue in practice. Recent work revisits the bias of first-order estimators under discontinuous dynamics by switching or weighting estimators~\citep{onoda2026does}.

Our work takes a complementary perspective: rather than interpolating between biased and unbiased estimators, we correct the first-order estimator directly, remaining unbiased under discontinuities while retaining low variance in smooth regions.
To achieve this correction, we draw on the idea of using distribution theory to obtain unbiased gradients through discontinuities, an approach pioneered in differentiable rendering. \citet{LiDMC} first identified that hard edges in ray-traced scenes give rise to Dirac delta contributions and proposed edge-sampling to handle them. \citet{BangaruMichel2021DiscontinuousAutodiff} and \citet{michelDistributions} subsequently systematized this approach to arbitrary parametric discontinuities in Monte Carlo integrands. Outside rendering, \citet{Wonyeol2018} derived unbiased reparameterization gradients for non-differentiable models by adding boundary contributions estimated through manifold sampling.
Our work transfers this perspective to the randomized smoothing setting in robotics, and more particularly in the context of differentiable simulation. 
Specifically, we explain the failure of the first-order gradient estimator and derive corrected estimators by leveraging distributional derivatives, treating nonsmooth functions as Schwartz distributions \citep{rudin1974functional}. 

Building on this analysis, we derive a corrected formula for the gradient of the smoothed surrogate that explicitly accounts for discontinuity contributions that are missed by standard first-order estimators. When the discontinuity structure is known, this formulation yields unbiased estimators. 
We instantiate this as a deterministic quadrature scheme (\textit{QFoBG}) for differentiable collision detection on 3D meshes, achieving lower error and computational cost than standard Monte Carlo methods. 
For environments where discontinuities are unknown, we propose the Corrected First-order Bundled Gradient (\textit{CFoBG}). 
This estimator requires no knowledge of the discontinuity structure yet remains fully unbiased. On locomotion tasks, \textit{CFoBG} reduces estimator variance by 3--4 orders of magnitude compared to zeroth-order baselines when $f$ is smooth, matches their variance in the presence of discontinuities, and avoids the bias inherent to standard first-order estimators.

The remainder of this paper is structured as follows. Section~\ref{sec:background} establishes the necessary background on randomized smoothing and the standard first-order bundled gradient. Building on this foundation, Section~\ref{sec:method} introduces our two corrected first-order gradient estimators. Section~\ref{sec:experiment} then validates these estimators through concrete applications in differentiable simulation, before we conclude in Section~\ref{sec:ccl}.

\section{Background}
\label{sec:background}

\subsection{Randomized smoothing}

Let $f:\mathbb{R}^n \to \mathbb{R}$ be a (possibly nonsmooth) function. Randomized smoothing replaces $f$ with a smooth surrogate $f_p$ defined as the convolution of $f$ with a probability density $p$:
\begin{equation}\label{eq:smoothing}
  f_p(x) \;:=\; \mathbb{E}_{\omega\sim p}\bigl[f(x+\omega)\bigr]
       \;=\; \int_{\mathbb{R}^n} f(x+\omega)\,p(\omega)\,\mathrm{d}\omega = (f\star p)(x).
\end{equation}
Throughout, we assume that $p$ is a smooth and symmetric density (i.e., $p(-x)=p(x)$); a common choice is the isotropic Gaussian $p_\sigma(x) \propto \exp(-\|x\|^2/(2\sigma^2))$.
Intuitively, $f_p$ is obtained by averaging $f$ over random perturbations of its input, which has the effect of ``blurring out'' any sharp features such as kinks or discontinuities.
In particular, even when $f$ itself is not differentiable, $f_p$ inherits the smoothness of~$p$, so that $\nabla f_p$ is well-defined and can serve as a smooth surrogate gradient for optimization problems involving~$f$.
Since $f_p$ is generally not available in closed form, both $f_p$ and its gradient $\nabla f_p$ are usually estimated via Monte Carlo sampling.
To derive expressions for $\nabla f_p$, when $f$ is $\mathcal{C}^1$, we rely on a classical property of convolutions: the derivative of a convolution can be computed by differentiating either factor, i.e. 
\begin{equation}
\nabla f_p = (\nabla f) \star p = f \star (\nabla p).
\end{equation}
Each choice leads to a different Monte Carlo estimator with distinct properties, as we discuss next.
However, when $f$ is discontinuous, the identity $\nabla f_p = (\nabla f) \star p$ breaks down---a point we address in Section~\ref{sec:method}.

\subsection{Zeroth-order bundled gradient (ZoBG)}
\label{zobg}

Starting from $\nabla f_p = f \star (\nabla p)$, which is always valid when $p$ is smooth, one obtains the zeroth-order bundled gradient used in~\citet{bundlegradient,leverasgingRS,dodifferentiable}:
\begin{equation}\label{eq:zobg}
  \nabla f_p(x)
    = -\,\mathbb{E}_{\omega\sim p}\bigl[f(x+\omega)\,\nabla\log p(\omega)\bigr].
\end{equation}
This expression only requires evaluations of $f$ and is valid regardless of the smoothness of $f$. 
A simple and effective variance reduction technique is to subtract the control variate $f(x)\,\nabla\log p(\omega)$ inside the expectation~\citep{mcbook}:
\begin{equation}\label{eq:zobg-cv}
  \nabla f_p(x)
    = -\,\mathbb{E}_{\omega\sim p}\bigl[\bigl(f(x+\omega) - f(x)\bigr)
      \,\nabla\log p(\omega)\bigr],
\end{equation}
since $\mathbb{E}_{\omega\sim p}[f(x)\nabla\log p(\omega)] = 0$ for any smooth density $p$, so the subtracted term vanishes in expectation. This is a classic control variate which significantly reduces variance~\citep{bundlegradient,leverasgingRS,dodifferentiable}. 
In practice, $\nabla f_p(x)$ is approximated using Monte Carlo estimation by averaging over $N$ i.i.d.\ samples $\omega_1,\ldots,\omega_N \sim p$.
We also consider the antithetic ZoBG estimator:
\begin{equation}\label{eq:zobg-anti}
  \widehat{\nabla}_{\mathrm{ZoBG}}^{\,\mathrm{anti}} f_p(x)
    = -\,\frac{1}{N}\sum_{k=1}^{N}
      \frac{f(x+\omega_k) - f(x-\omega_k)}{2}
      \;\nabla\log p(\omega_k),
\end{equation}
which requires $2N$ evaluations of $f$ but cancels all even-order terms in the Taylor expansion when $f$ is smooth, also contributing to variance reduction~\citep{mcbook}.
It is worth noting that, as further discussed by~\citet{dodifferentiable,leverasgingRS}, the score-function identity underlying ZoBG also appears in reinforcement learning as the REINFORCE policy gradient~\citep{williams1992simple}.

\subsection{First-order bundled gradient (FoBG)}
When derivatives of $f$ are available, one can instead attempt to differentiate $f$ under the integral sign. 
When $f$ is $\mathcal{C}^1$ and under a domination condition on $\nabla f$, differentiating under the integral sign yields the first-order bundled gradient used in~\citet{bundlegradient,leverasgingRS,dodifferentiable}:
\begin{equation}\label{eq:fobg-naive}
  \nabla f_p(x)
    \;=\; \mathbb{E}_{\omega\sim p}\bigl[\nabla f(x+\omega)\bigr],
\end{equation}
which in practice is approximated by averaging $\nabla f(x+\omega_k)$ over $N$ i.i.d. samples $\omega_k \sim p$.
As with ZoBG, we also consider an antithetic variant:
\begin{equation}\label{eq:fobg-anti}
  \widehat{\nabla}_{\mathrm{FoBG}}^{\,\mathrm{anti}} f_p(x)
    = \frac{1}{N}\sum_{k=1}^N \frac{\nabla f(x+\omega_k) + \nabla f(x-\omega_k)}{2},
\end{equation}
which requires $2N$ gradient evaluations but cancels all odd-order terms in the Taylor expansion of $\nabla f$, reducing variance when $f$ is smooth.

These estimators approximate $\nabla f_p$ by averaging the classical gradient $\nabla f$, and are expected to have lower variance when $\nabla f$ is well-behaved~\citep{dodifferentiable, leverasgingRS}.
However, in the presence of discontinuities, the smoothed gradient is still well-defined as $\nabla f_p = f \star (\nabla p)$, but the identity $\nabla f_p = (\nabla f) \star p$ no longer holds,
so naively applying~\eqref{eq:fobg-naive} yields a biased estimator of $\nabla f_p$.
This is precisely the failure mode identified by~\citet{dodifferentiable}: on problems with discontinuous data (e.g. hard contact, Heaviside-like maps), the first-order estimator~\eqref{eq:fobg-naive} can return ``wrong'', biased gradient estimates, which might hinder downstream exploitation of these gradients~\citep{dodifferentiable}.

\section{Method}
\label{sec:method}

In this section, we develop our framework for unbiased first-order randomized smoothing. We first apply generalized derivative calculus to identify bias in standard estimators, deriving a formally corrected gradient that explicitly captures discontinuity terms. Since tracking these discontinuities is often intractable, Section~\ref{sec:hybrid} introduces the Corrected First-order Bundled Gradient (\textit{CFoBG}). \textit{CFoBG} requires no prior knowledge of the discontinuity structure: it evaluates smooth gradient components directly and captures jump corrections via an unbiased zeroth-order residual. Finally, we analyze the bounds on its variance and its asymptotic behavior as the smoothing parameter $\sigma$ decays.

\subsection{Gradient correction via discontinuity terms}

The classical gradient $\nabla f$ does not capture the full derivative of a discontinuous function: it misses the contribution of the discontinuities. The appropriate notion is that of distributional (or generalized) derivative, in the sense of Schwartz~\citep{rudin1974functional}.
For a piecewise-$\mathcal{C}^1$ function $f$ with discontinuity surfaces $\{\Sigma_i\}$, its generalized derivative $Df$ is given by~\citet[chap.~6]{rudin1974functional}, \citep[Thm.~3.5.7]{golse}:
\begin{equation}\label{eq:jump-formula}
    Df
    \;=\; \underbrace{\nabla f\vphantom{\sum_i}}_{\text{classical gradient}}
    \;+\; \underbrace{\sum_i\, s^{\Sigma_i}_f \;\xi_i}_{\text{discontinuity terms}},
\end{equation}
where $\xi_i$ is the surface measure on $\Sigma_i$, and $s^{\Sigma_i}_f(x) \in \mathbb{R}^n$ is the vector-valued signed jump of $f$ across $\Sigma_i$ at $x \in \Sigma_i$, defined by
\begin{equation}
  s^{\Sigma_i}_f(x)
    = \vec{n}(x)
      \lim_{t\to 0^+}
      \bigl[f(x+t\vec{n}(x)) - f(x-t\vec{n}(x))\bigr],
\end{equation}
where $\vec{n}(x)\in\mathbb{R}^n$ is the unit normal to $\Sigma_i$ at $x$ and $\lim_{t\to 0^+}[f(x+t\vec{n}(x)) - f(x-t\vec{n}(x))]$ is the scalar jump amplitude.
In dimension $n=1$, each surface $\Sigma_i$ reduces to a point $x_i$ and $\xi_i$ is a Dirac mass $\delta_{x_i}$.
Convolving this generalized derivative with $p$, we obtain the corrected first-order gradient of the smoothed surrogate~\citep[Thm.~6.30]{rudin1974functional}:

\begin{theorem}\label{thm:corrected-fobg}
Let $f$ be piecewise-$\mathcal{C}^1$ with a finite collection of discontinuity surfaces $\{\Sigma_i\}$, each an oriented hypersurface, continuous and differentiable almost everywhere, and intersecting only on sets of $(n-1)$-dimensional measure zero.
Assume that:
\begin{enumerate}
  \item $\mathbb{E}_{\omega \sim p}[\|\nabla f(x+\omega)\|] < \infty$ locally uniformly in $x$,
  \item $\displaystyle\int_{\Sigma_i} p(z-x)\,\|s^{\Sigma_i}_f(z)\|\,
        \mathrm{d}\xi_i(z) < \infty$ for each $i$.
\end{enumerate}
Then,
\begin{equation}\label{eq:fobg-correct}
  \nabla f_p(x)
  \;=\;
  \underbrace{
    \mathbb{E}_{\omega\sim p}\bigl[\nabla f(x+\omega)\bigr]
  }_{\text{smooth part (standard FoBG)}}
  \;+\;
  \underbrace{
    \sum_i \int_{\Sigma_i}
      p(z-x)\,s^{\Sigma_i}_f(z)\,\mathrm{d}\xi_i(z)
  }_{\text{discontinuity corrections}}.
\end{equation}
\end{theorem}

The first-order estimator used in~\citet{dodifferentiable, leverasgingRS} corresponds to keeping only the first term of~\eqref{eq:fobg-correct} while the discontinuity correction terms are entirely absent.
This is the precise source of failure.
For instance, for the Heaviside step function, $\mathcal{H}(x)=\mathbf{1}_{x> 0}$, the classical gradient $\nabla \mathcal{H}$ is zero a.e., so the standard FoBG \eqref{eq:fobg-naive} returns $\nabla \mathcal{H}_p(x) = 0$.
By contrast, applying \cref{thm:corrected-fobg}, we have a discontinuity surface $\Sigma = \{0\}$ with jump $s^{\Sigma}_\mathcal{H}(0) = 1$ so $\nabla \mathcal{H}_p(x) = \int_{\{0\}}p(z-x)\,\delta_0(z) = p(0-x)$, which is exactly the true smoothed gradient $\nabla \mathcal{H}_p(x) = p(-x)$.

\paragraph{Validity of the assumptions in simulators.}
Over a finite horizon, a fixed-step simulator composes finitely many piecewise-smooth maps, so the resulting map is piecewise smooth with finitely many pieces, and fixed-step integration rules out event accumulation (Zeno behavior, see~\citet{armin}).
On a compact region, and when trajectories cross the discontinuity surfaces transversally (i.e., with nonzero normal velocity, see~\citet{armin}), the discontinuity set is thus a finite union of smooth hypersurfaces of finite area.
Degenerate events such as simultaneous contacts lie on intersections of these surfaces, which have zero surface measure and do not contribute to~\eqref{eq:fobg-correct}, while active-set changes in complementarity-based contact only create kinks, leaving the map continuous and piecewise-$\mathcal{C}^1$.
Near grazing contacts, gradients may blow up as an integrable inverse square-root singularity, which is why \cref{thm:corrected-fobg} requires integrable rather than bounded gradient terms.

\paragraph{Estimation with known discontinuity surfaces.}
When the discontinuity surfaces $\{\Sigma_i\}$ are known and can be sampled via a proposal density $q_i$ on $\Sigma_i$, the correction terms can be estimated by importance sampling, drawing $M$ i.i.d.\ samples \mbox{$z_1,\ldots,z_M \sim q_i$}:
\begin{equation}\label{eq:rs1-mc}
  \widehat{\nabla}f_p(x)
    = \frac{1}{N}\sum_{k=1}^N \nabla f(x+\omega_k)
    + \sum_i \frac{1}{M}\sum_{k=1}^M 
      \frac{p(z_{i, k} - x)\,s^{\Sigma_i}_f(z_{i, k})}{q_i(z_{i, k})},
      \quad \omega_k \stackrel{\text{i.i.d.}}{\sim} p,\;\; z_{i, k} \stackrel{\text{i.i.d.}}{\sim} q_i.
\end{equation}

This is the case in structured settings where the discontinuity surfaces are accessible by construction. In differentiable rendering,~\citet{BangaruMichel2021DiscontinuousAutodiff, michelDistributions, LiDMC} compute derivatives similarly, requiring boundary sampling along discontinuities.
In robotics, discontinuity sampling can also be leveraged.
For instance, in differentiable collision detection, randomized smoothing is applied to mesh support functions to obtain derivatives of inter-geometry distances or witness points~\citep{louisRSdiffcoal}.
There, the discontinuity surfaces are cones attached to the edges of the mesh, and the surface integrals of~\eqref{eq:fobg-correct} can even be computed by deterministic quadrature rather than sampling.
We call the resulting zero-variance estimator QFoBG and detail it in Section~\ref{sec:experiment1}.
However, in the general case, several challenges limit the direct applicability of~\cref{thm:corrected-fobg}:
\subparagraph{Combinatorial explosion.}
Even in simple physical systems, the number of discontinuity surfaces can be huge.
For instance, chaotic systems such as the Sinai billiard \citep{sinai} exhibit an exponentially growing number of discontinuity surfaces as the simulation horizon increases.

\subparagraph{Composition of simulation steps.}
In many robotic applications, we consider a composition of $T$ time steps, for instance in simulation: $\mathrm{sim}=\mathrm{step}_T\circ\cdots \circ\mathrm{step}_1$.
Even if the discontinuity surfaces of each step are known, recovering those of the full composition is costly because discontinuities introduced at different time steps may cancel one another.

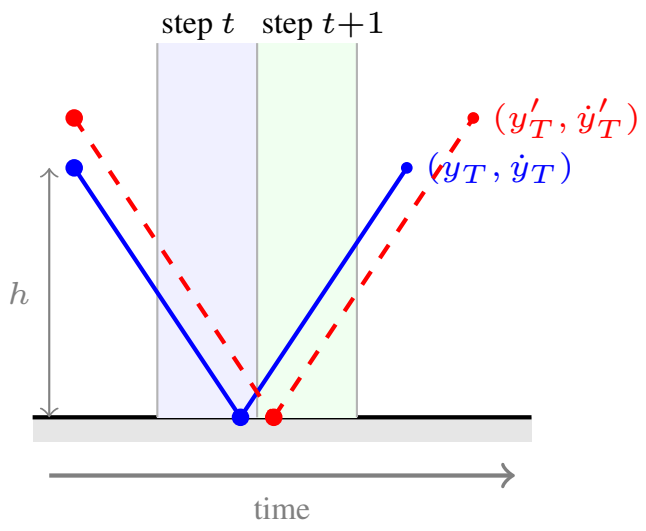
\begin{wrapfigure}{r}{0.32\textwidth}
    \centering
    \vspace{-0pt}
    \begin{tikzpicture}[scale=0.55, every node/.style={font=\scriptsize}]
        \fill[gray!20] (-0.5,0) rectangle (5.5,-0.3);
        \draw[thick] (-0.5,0) -- (5.5,0);

        \fill[blue!6] (1.0,0) rectangle (2.2,4.5);
        \fill[green!6] (2.2,0) rectangle (3.4,4.5);
        \draw[gray!60] (1.0,0) -- (1.0,4.5);
        \draw[gray!60] (2.2,0) -- (2.2,4.5);
        \draw[gray!60] (3.4,0) -- (3.4,4.5);
        \node[font=\tiny] at (1.5,4.7) {step $t$};
        \node[font=\tiny] at (3.0,4.7) {step $t{+}1$};

        \fill[blue] (0,3.0) circle (3pt);
        \draw[blue, thick] (0,3.0) -- (2.0,0);
        \fill[blue] (2.0,0) circle (3pt);
        \draw[blue, thick] (2.0,0) -- (4.0,3.0);
        \fill[blue] (4.0,3.0) circle (2pt);
        \node[right, font=\tiny, blue] at (4.0,3.0) {$(y_T,\dot{y}_T)$};

        \fill[red] (0,3.6) circle (3pt);
        \draw[red, thick, dashed] (0,3.6) -- (2.4,0);
        \fill[red] (2.4,0) circle (3pt);
        \draw[red, thick, dashed] (2.4,0) -- (4.8,3.6);
        \fill[red] (4.8,3.6) circle (2pt);
        \node[right, font=\tiny, red] at (4.8,3.6) {$(y_T',\dot{y}_T')$};

        \draw[<->, gray, thin] (-0.3,0) -- (-0.3,3.0) node[midway, left, font=\tiny] {$h$};

        \draw[->, gray, thick] (-0.3,-0.7) -- (5.3,-0.7);
        \node[font=\tiny, gray] at (2.5,-1.1) {time};
    \end{tikzpicture}
    \caption{Increasing $h$ by $\varepsilon$ shifts the impact from step $t$ to step $t{+}1$. A discontinuity surface is crossed at each step, but the final state $(y_T, \dot{y}_T)$ varies continuously.}
    \label{fig:bouncing_ball}
    \vspace{0pt}
\end{wrapfigure}
As an illustration, consider a ball dropped from a height $h$ above a flat ground (Figure~\ref{fig:bouncing_ball}). At time $t$, it hits the ground and bounces. Increasing $h$ slightly causes the ball to miss the ground at time $t$ (crossing one discontinuity surface of $\mathrm{step}_t$) but to hit it at time $t{+}1$ instead (crossing a discontinuity surface of $\mathrm{step}_{t+1}$).
The map from initial height to final position at time $T$ remains continuous: the two discontinuities cancel each other.
Sampling one discontinuity surface without its compensating counterpart does not merely leave the estimator incomplete: it actively injects a spurious correction term.

\subparagraph{Non-commutativity with composition.}
Randomized smoothing applied to a composition of functions is not equivalent to composing the individually smoothed functions: $(f\circ g)_p \neq f_p\circ g_p$ in general. For instance, taking $f=g=\mathcal{H}$ (Heaviside) and $p=\mathcal{N}(0,\sigma^2)$, we have $(\mathcal{H}\circ \mathcal{H})_p(x)=\Phi(x/\sigma)$ while $\mathcal{H}_p\circ \mathcal{H}_p(x)=\Phi(\Phi(x/\sigma)/\sigma)$, which differ by a factor of 22 at $x=-2,\,\sigma=1$. This means that smoothing a full simulator end-to-end is fundamentally different from smoothing each step independently, further complicating the use of per-step discontinuity information.

\subsection{\textit{CFoBG} estimator}
\label{sec:hybrid}
When the discontinuity surfaces $\{\Sigma_i\}$ are unknown, the corrected estimator~\eqref{eq:rs1-mc} is not directly applicable.
We propose the Corrected First-order Bundled Gradient estimator (\textit{CFoBG}) for smoothing with a Gaussian kernel that relies solely on pointwise evaluations of $f$ and $\nabla f$.
Following the decomposition of Theorem~\ref{thm:corrected-fobg}, it estimates the smooth part $\mathbb{E}_\omega[\nabla f(x+\omega)]$ via first-order evaluations of $\nabla f$, and approximates the unknown discontinuity corrections via a zeroth-order residual.
Throughout this section, to bound variance, we assume that $f$ is piecewise-$\mathcal{C}^3$ with derivatives of at most polynomial growth on each smooth piece.
This hypothesis is not necessary to obtain the unbiasedness of the following estimator.

The CFoBG estimator aims to estimate the smooth term and the discontinuity term of~\eqref{eq:fobg-correct} separately.
The smooth part is estimated using the antithetic FoBG estimator~\eqref{eq:fobg-anti}:
\begin{equation}
  \widehat{g}^{\mathrm{smooth}}
  \;=\; \frac{1}{N}\sum_{k=1}^{N}
        \frac{\nabla f(x+\omega_k)+\nabla f(x-\omega_k)}{2}.
  \label{eq:gsmooth}
\end{equation}
The discontinuity corrections are estimated by a zeroth-order residual. To preserve unbiasedness, we use a leave-one-out construction: for each $k$, let $\widehat{g}^{\mathrm{smooth}}_{-k}$ denote~\eqref{eq:gsmooth} computed on all samples except $k$, ensuring independence between $\omega_k$ and $\widehat{g}^{\mathrm{smooth}}_{-k}$.
Then:
\begin{equation}
  \widehat{g}^{\mathrm{jump}}
  \;=\; \frac{1}{N}\sum_{k=1}^{N}
    \frac{\omega_k\,
      \bigl(f(x+\omega_k)-f(x-\omega_k)
            -2\,\omega_k^\top\widehat{g}^{\mathrm{smooth}}_{-k}\bigr)}
         {2\sigma^2},
  \label{eq:gjump}
\end{equation}
and the CFoBG estimator is
\begin{equation}
  \widehat{\nabla}_{\mathrm{CFoBG}} f_p(x)
  \;=\; \widehat{g}^{\mathrm{smooth}} + \widehat{g}^{\mathrm{jump}}.
  \label{eq:split}
\end{equation}
Since $\omega_k$ is independent of $\widehat{g}^{\mathrm{smooth}}_{-k}$, the estimator $\widehat{\nabla}_{\mathrm{\textit{CFoBG}}} f_p(x)$ is unbiased and achieves variance $O(\sigma^4/N)$ away from discontinuities (\Cref{prop:cfobg-unbiased,prop:cfobg-var}, Figure~\ref{fig:variance}), which is significantly better than ZoBG whose variance is $O(\|\nabla f\|^2/N)$ away from discontinuities.
Furthermore, since $\widehat{g}^{\mathrm{smooth}}$ is an unbiased estimator of the smooth term of~\eqref{eq:fobg-correct}, it follows that $\widehat{g}^{\mathrm{jump}}$ is an unbiased estimator of the jump correction of~\eqref{eq:fobg-correct}.
Unlike AoBG~\citep{dodifferentiable}, which retains bias near discontinuities (Figure~\ref{fig:aobg_bias}, Appendix~\ref{app:aobg}), CFoBG carries no such bias by construction.

CFoBG requires $2N$ evaluations of both $f$ and $\nabla f$. With a fused value-and-gradient pass, as provided by differentiable simulators, this is the same cost as the antithetic FoBG estimator, since computing the leave-one-out means is a negligible post-processing of the samples.

\subsection{Further analysis}

\begin{figure}[b ]
    \centering
    \includegraphics[width=0.85\linewidth, trim=60 35 130 45, clip]{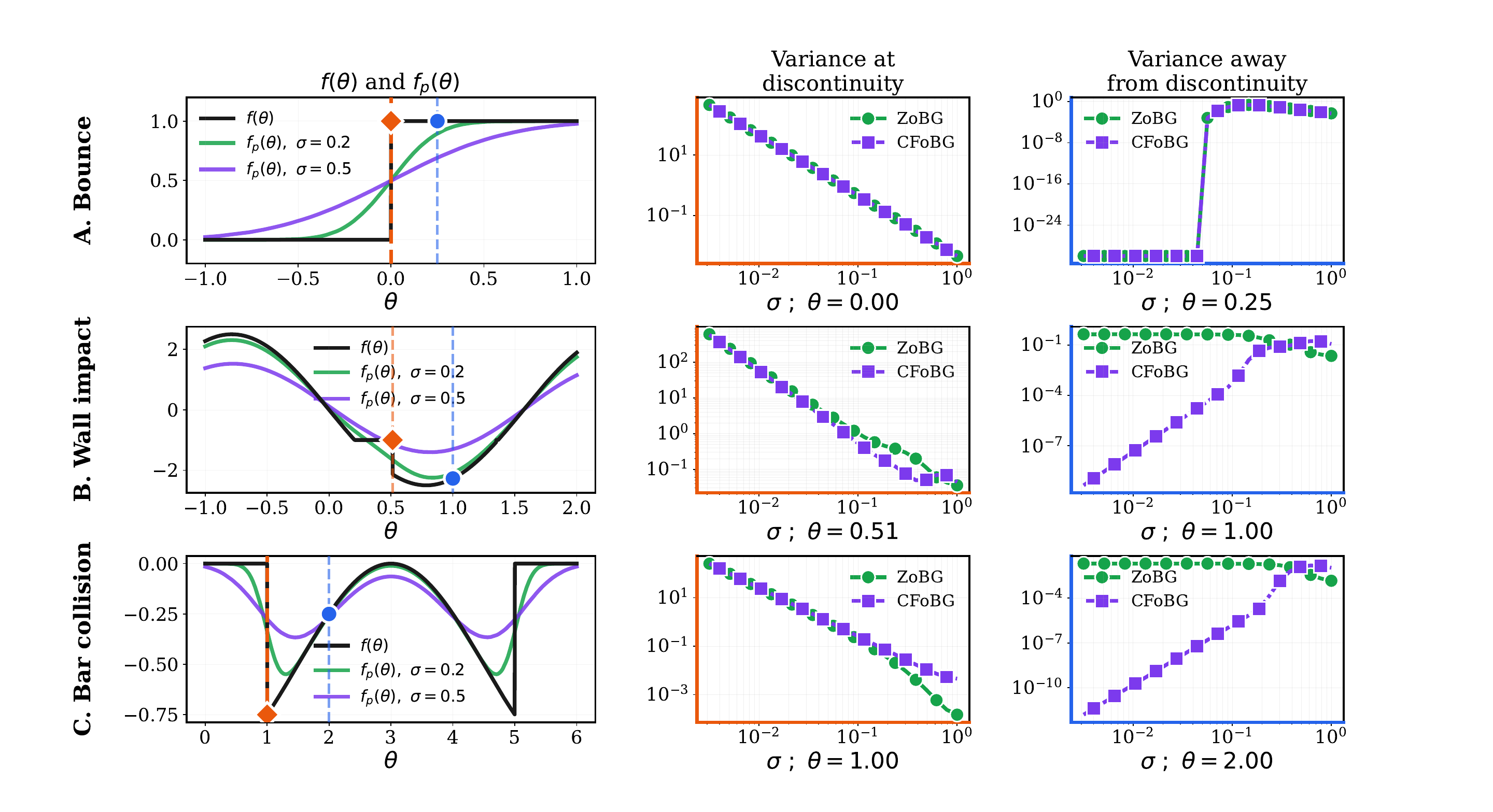}
    \caption{Estimator variance on three tasks involving discontinuity from \citet{dodifferentiable}. Columns: $f(\theta)$ and $f_p(\theta)$, variance at and away from discontinuities as a function of $\sigma$. \textit{CFoBG} matches ZoBG near discontinuities but achieves $O(\sigma^4/N)$ variance away from them. Contrary to \citet{dodifferentiable}, our first-order estimator is unbiased.}
    \label{fig:variance}
\end{figure}

\paragraph{Behavior near discontinuities.}
Near a discontinuity surface, the variance of the ZoBG and \textit{CFoBG} estimators is dominated by the jump contribution, which is $O(1/(N\sigma^2))$.
In particular, the improvements of \textit{CFoBG} over ZoBG only manifest away from discontinuities (Proposition~\ref{prop:near-disc}, Figure~\ref{fig:variance}): near a discontinuity, the local gradient $\nabla f(x)$ is a poor predictor of the function's behavior, so first-order information does not provide significant variance reduction.

\paragraph{Relevance as $\sigma\to 0$.}
In randomized smoothing pipelines, $\sigma$ is typically annealed toward zero as optimization progresses~\citep{leverasgingRS}.
In this regime, ZoBG variance stays at $O(\|\nabla f(x)\|^2/N)$, while \textit{CFoBG} achieves $O(\sigma^4/N)$ away from discontinuities, a gain of order $\|\nabla f\|^2/\sigma^4$ that grows as $\sigma\to 0$.

\section{Applications to differentiable simulation}
\label{sec:experiment}
\subsection{Differentiable collision detection}
\label{sec:experiment1}

In robotics, differentiable collision detection enables the computation of derivatives of geometric quantities such as the minimum distance between two convex bodies or their witness points with respect to the poses of the bodies.
These derivatives are critical in applications ranging from differentiable simulation~\citep{dojo, lidec2024, brax} to trajectory optimization~\citep{dietz2026robustrigidbodyassembly,howell2023calipsodifferentiablesolvertrajectory} and can be obtained by evaluating the Hessian of the support function of each geometry~\citep{louisRSdiffcoal}.

We consider a convex geometry $\mathcal{G}$ approximated by the convex hull $A$ of a set of vertices $\{v_1,\ldots,v_K\}\subset\mathbb{R}^3$.  The support function of $A$ is $\sigma_A(x)=\max_{1\le i\le K}\langle v_i,x\rangle$.
This function is piecewise affine: wherever the maximizer is unique, $\nabla\sigma_A(x)=\argmax_{v_i}\langle v_i,x\rangle$, so the gradient is piecewise constant.
Its classical Hessian is therefore either zero or undefined.
This is a direct consequence of the polytope being a piecewise-flat approximation of~$\mathcal{G}$: unlike the original smooth geometry, $A$ carries no curvature information.
To recover a meaningful Hessian, following~\citet{louisRSdiffcoal, berthet2020learning}, we smooth $\nabla\sigma_A$ by convolution with an isotropic Gaussian $p_\sigma$ and differentiate, yielding $\widetilde{H}(x) = \nabla_x\mathbb{E}_{\omega\sim p_\sigma}[\nabla\sigma_A(x+\omega)]$.

\paragraph{Smoothed Hessian.}
Let $R_i = \{x : \langle v_i, x\rangle \ge \langle v_k, x\rangle,\, \forall k\}$ be the region where $v_i$ is the maximizer of $\sigma_A$, so that $\nabla\sigma_A = v_i$ on the interior of $R_i$.
Applying Theorem~\ref{thm:corrected-fobg} componentwise to $\nabla\sigma_A$, and noting that the smooth part vanishes since $\nabla\sigma_A$ is piecewise constant, only the discontinuity contributions remain:
\begin{equation}\label{eq:smoothed_hessian}
  \widetilde{H}(x)
  \;=\;\sum_{(i,j)\in\mathcal{E}}(v_i-v_j)\otimes n_{ij}\;
  \underbrace{\int_{\Sigma_{ij}}p_\sigma(z-x)\,d\xi(z)}_{I_{ij}(x)},
\end{equation}
where $\mathcal{E}$ is the edge set of~$A$, $\Sigma_{ij}$ is the boundary between regions $R_i$ and $R_j$, and $n_{ij} = (v_i - v_j)/\|v_i - v_j\|$ is its unit normal pointing from $R_j$ to $R_i$.
Although we instantiate this formula with a Gaussian kernel, equation~\eqref{eq:smoothed_hessian} holds for any smooth, symmetric probability density~$p$; the specific kernel only enters in the evaluation of~$I_{ij}(x)$.
Note that the naive FoBG applied to this problem returns $\widetilde{H}(x) = 0$ for all $x$, completely missing the curvature information.
This is a direct instance of the failure mode described in Section~\ref{sec:method}.

\paragraph{Quadrature evaluation.}
\begin{wrapfigure}{r}{0.5\textwidth}
    \vspace{-1.5em}
    \centering
    \includegraphics[width=\linewidth, trim=0 0 0 0, clip]{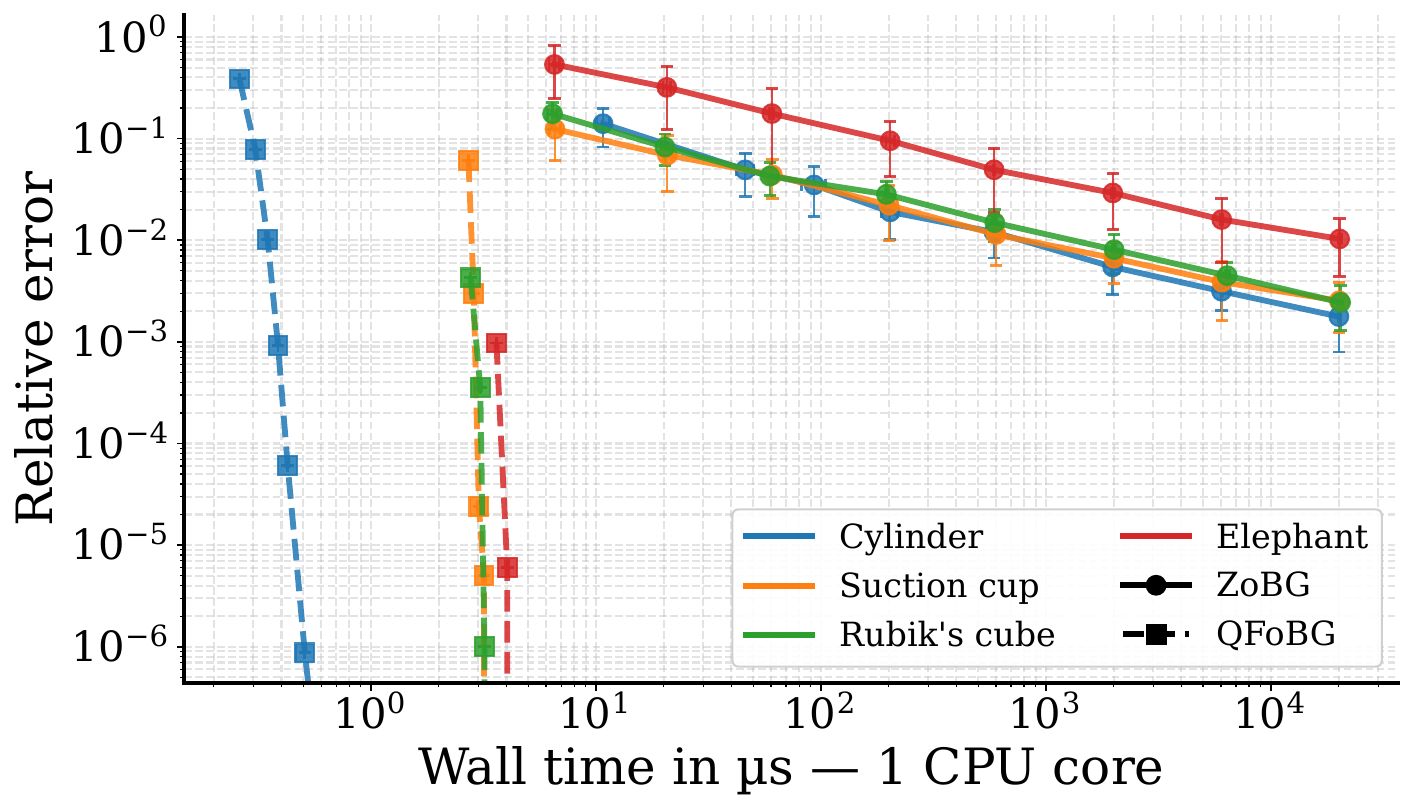}
    \caption{Average relative error of ZoBG and QFoBG as a function of computation time, for four different meshes. ZoBG computation time scales linearly with the number of MC samples; QFoBG computation time scales with the number of quadrature points.}
    \label{fig:rs0_vs_rs1}
    \vskip -1em
\end{wrapfigure}
Each ingredient of~\eqref{eq:smoothed_hessian} can be obtained in closed form (see Appendix~\ref{A4}), with only $I_{ij}(x)$ being approximated by a Gauss--Legendre quadrature.
We refer to this as: Quadrature First-order Bundled Gradient estimator ($\mathbf{QFoBG}$).  Because it involves no Monte Carlo sampling, QFoBG has zero variance; its only source of error is the quadrature approximation.
Computation time ranges from about $0.3\,\mu$s (tens of vertices) to a few $\mu$s (700 vertices) on a single CPU core, leading to practical timing performance for differentiable simulation, aligned with benchmarks in~\citet{lidec2024}.
\begin{figure}[t]
    \centering
    \setlength{\tabcolsep}{1pt}
    \renewcommand{\arraystretch}{0.8}
    \begin{minipage}[c]{0.75\textwidth}
    \begin{tabular}{>{\centering}m{0.5cm}ccccc}
        \small  & \small Mesh & \small Convex Hull & \small Gumbel & \small ZoBG & \small QFoBG \\[2pt]
        \raisebox{20pt}[\height][0pt]{\rotatebox{90}{\small $K=64$}} &
        \includegraphics[width=0.18\textwidth]{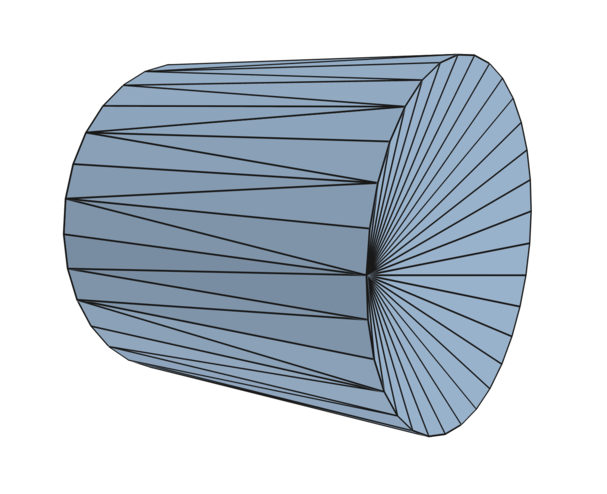} &
        \includegraphics[width=0.18\textwidth]{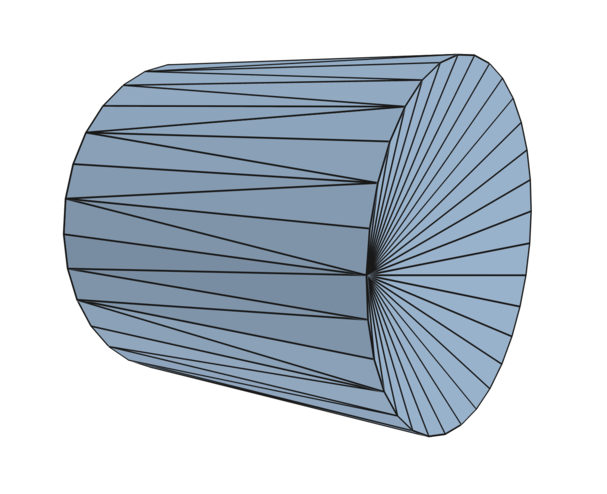} &
        \includegraphics[width=0.18\textwidth, trim=60 50 60 40, clip]{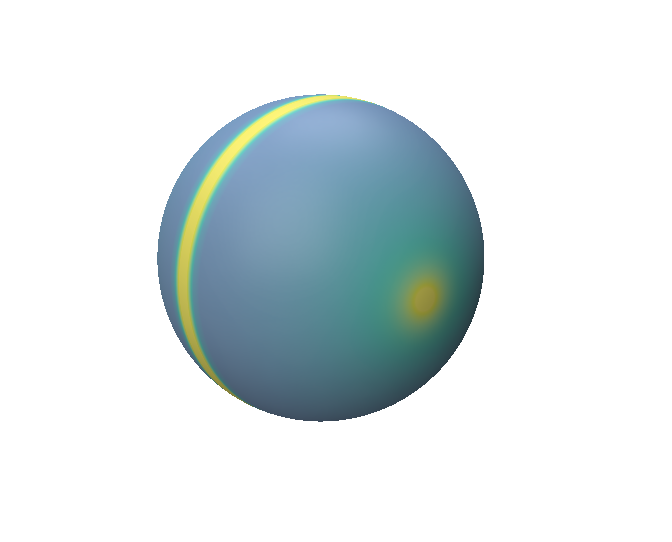} &
        \includegraphics[width=0.18\textwidth, trim=30 20 30 20, clip]{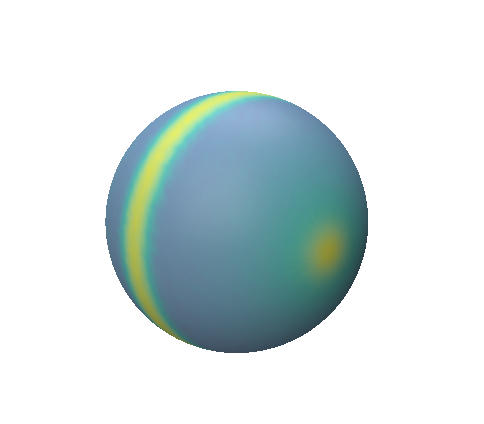} &
        \includegraphics[width=0.18\textwidth, trim=50 30 50 30, clip]{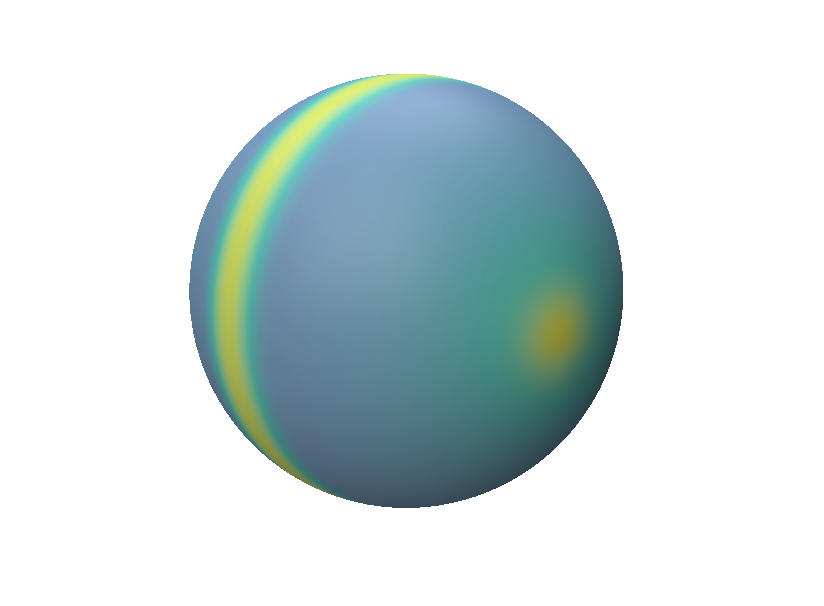} \\
        \raisebox{20pt}[\height][0pt]{\rotatebox{90}{\small $K=700$}} &
        \includegraphics[width=0.18\textwidth]{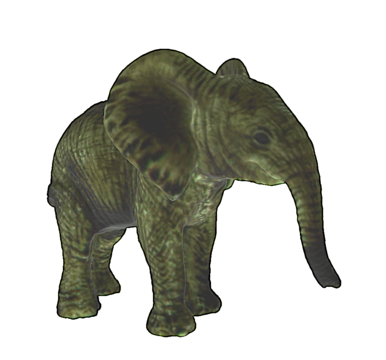} &
        \includegraphics[width=0.18\textwidth]{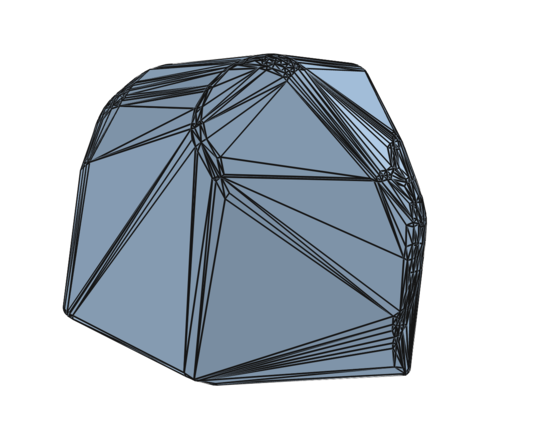} &
        \includegraphics[width=0.18\textwidth, trim=600 200 600 250, clip]{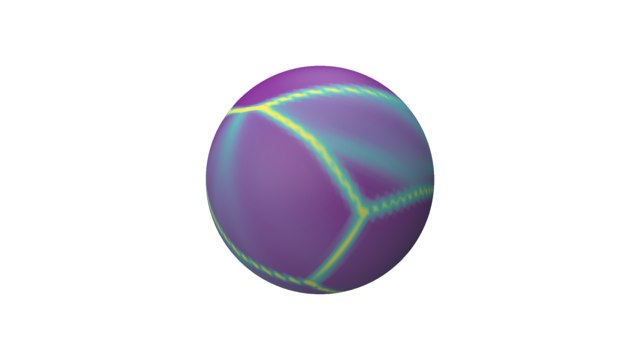} &
        \includegraphics[width=0.18\textwidth, trim=600 200 600 250, clip]{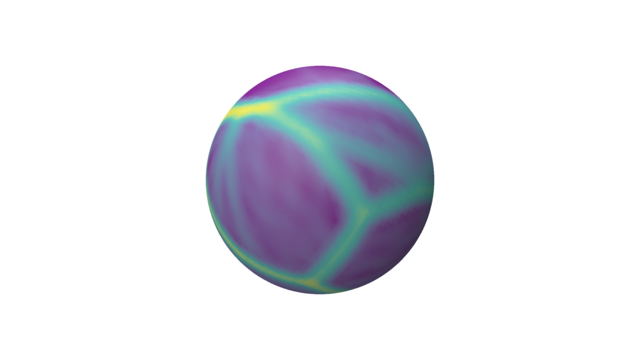} &
        \includegraphics[width=0.18\textwidth, trim=600 200 600 250, clip]{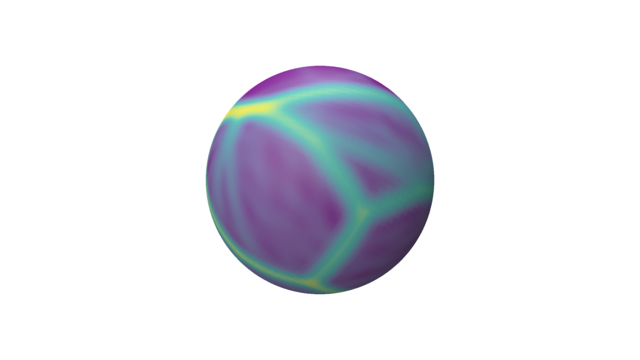} \\
        \raisebox{25pt}[\height][0pt]{\rotatebox{90}{\small $K=700$}} &
        \includegraphics[width=0.18\textwidth]{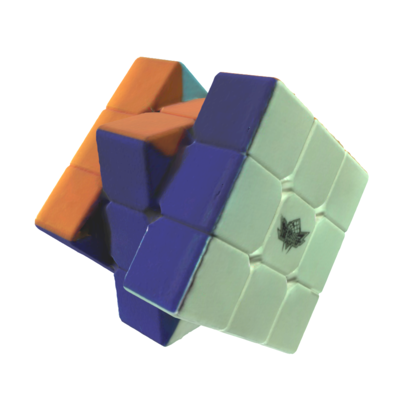} &
        \includegraphics[width=0.18\textwidth]{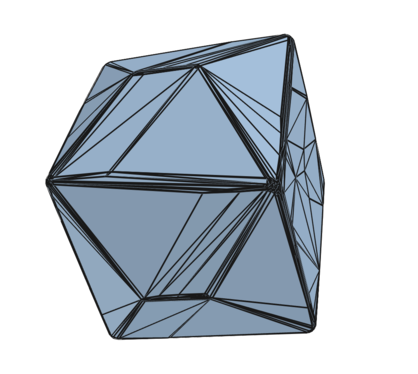} &
        \includegraphics[width=0.18\textwidth, trim=600 200 600 250, clip]{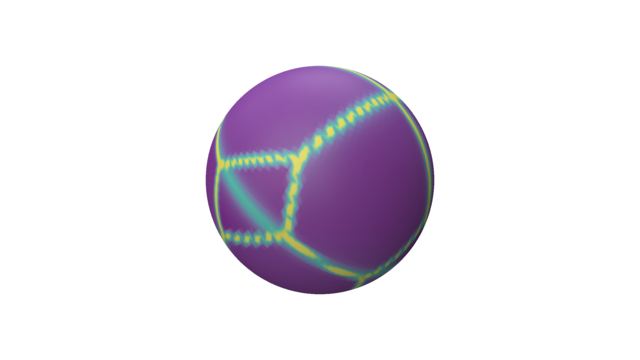} &
        \includegraphics[width=0.18\textwidth, trim=600 200 600 250, clip]{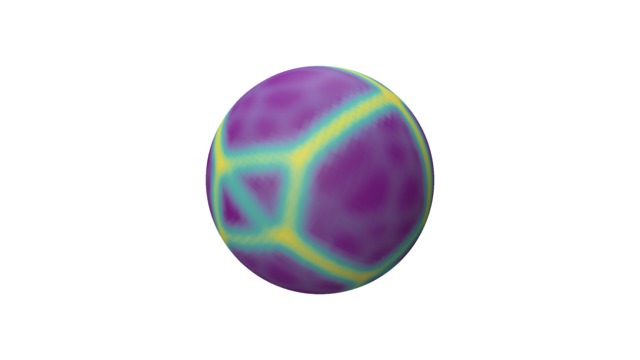} &
        \includegraphics[width=0.18\textwidth, trim=600 200 600 250, clip]{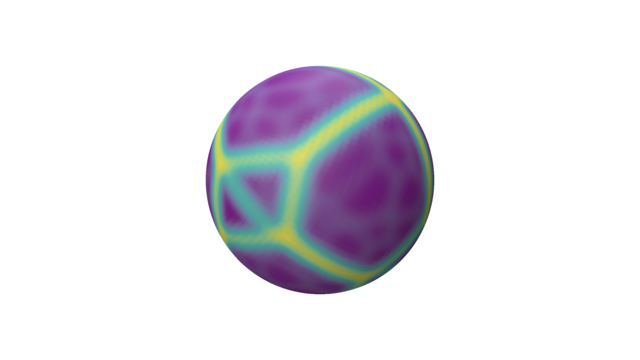} \\
        \raisebox{25pt}[\height][0pt]{\rotatebox{90}{\small $K=700$}} &
        \includegraphics[width=0.18\textwidth]{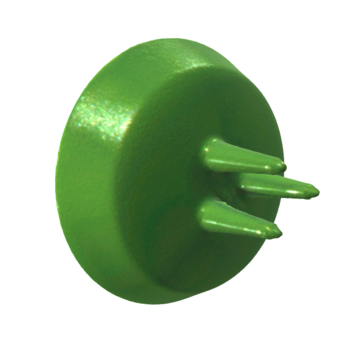} &
        \includegraphics[width=0.18\textwidth,trim=40 0 40 0, clip]{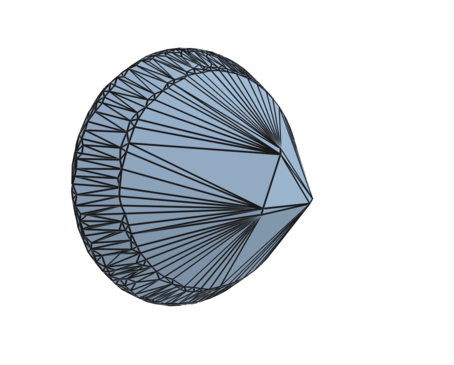} &
        \includegraphics[width=0.18\textwidth, trim=600 200 600 250, clip]{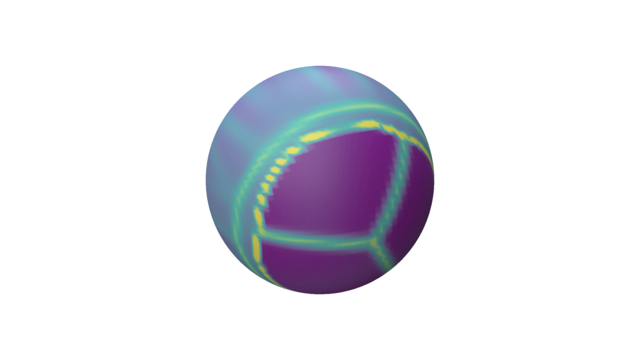} &
        \includegraphics[width=0.18\textwidth, trim=600 200 600 250, clip]{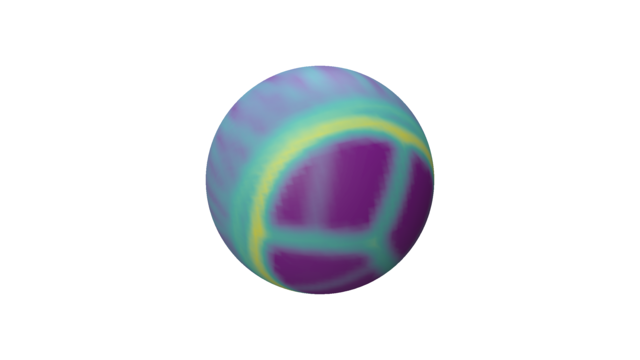} &
        \includegraphics[width=0.18\textwidth, trim=600 200 600 250, clip]{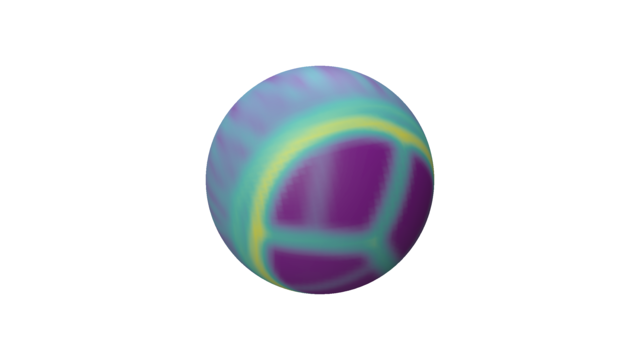} \\
    \end{tabular}
    \end{minipage}%
    \hspace{-0pt}%
    \begin{minipage}[c]{0.15\textwidth}
        \includegraphics[width=1\textwidth,height=0.38\textheight]{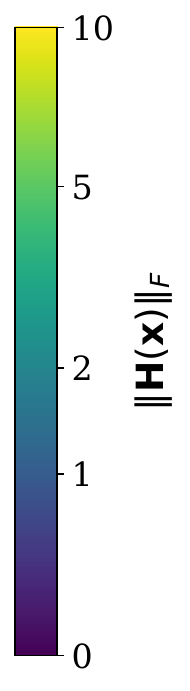}
    \end{minipage}
\caption{\textbf{Smoothed support-function Hessian visualized on $\mathbb{S}^2$.} 
Each point $x$ is colored by $\log(1+\|{H}(x)\|_F)$.
Columns show the original mesh and its number of vertices, its convex hull, and the Hessian computed by Gumbel smoothing, ZoBG ($10^5$ samples), and QFoBG (closed form, ours).
Gumbel smoothing perturbs vertex scores rather than the query point, producing dotted artifacts along edges and missing curvature where ZoBG and QFoBG agree on non-zero values.
Meshes (except the cylinder) are from the GraspNet dataset~\citep{suctionnet}.
}
    \label{fig:qualitative}
\end{figure}

\paragraph{Experiments.}
We compare QFoBG against the zeroth-order baseline ZoBG, which estimates $\widetilde{H}$ by Monte Carlo following equation~\eqref{eq:zobg}.

\textit{Convergence comparison.}
Figure~\ref{fig:rs0_vs_rs1} reports the relative Frobenius error $\|\widetilde{H} - \widetilde{H}^{\star}\|_F / \|\widetilde{H}^{\star}\|_F$ as a function of computation time, where the ground truth $\widetilde{H}^{\star}$ is computed by QFoBG with 64 quadrature points.
Both estimators are evaluated on four meshes of increasing complexity (see Figure~\ref{fig:qualitative}) at a randomly drawn unit direction~$x$.
ZoBG converges as $O(M^{-1/2})$, where $M$ is the number of Monte Carlo samples, and requires on the order of $10^3\,\mu$s to reach a relative error of $10^{-2}$. 
QFoBG achieves $10^{-5}$ in at most a few microseconds through exponential convergence in the number of quadrature points, yielding several orders of magnitude improvement at equal budget.

\textit{Validation on GraspNet.}\;
To confirm the correctness of QFoBG on a large and diverse set of geometries, we evaluate it on all meshes of the GraspNet dataset~\citep{suctionnet}.  In every case, ZoBG with a large number of samples converges to the value returned by QFoBG, confirming correctness.

\paragraph{Qualitative comparison with Gumbel smoothing.}
To visualize a Hessian map $x \mapsto {H}(x)$ across all directions simultaneously, we render a unit sphere where each point $x\in\mathbb{S}^2$ is colored by $\log(1+\|{H}(x)\|_F)$: high values indicate directions of large curvature of the support function, while low values correspond to flat regions.
A closed-form Hessian approximation also exists under Gumbel smoothing~\citep{louisRSdiffcoal}, which replaces the $\argmax$ in $\nabla \sigma_A$'s expression by a softmax.
However, Gumbel smoothing perturbs vertex scores $\langle v_i , x \rangle$ rather than the query point $x$, so it does not correspond to a convolution with a fixed kernel. As visible in Figure~\ref{fig:qualitative}, this produces dotted artifacts along edges and misses curvature where ZoBG and QFoBG agree on non-negligible values. By contrast, $\widetilde{H}$ relies on an isotropic Gaussian of standard deviation $\sigma$, which has a clear geometric interpretation as the spatial averaging scale.
Figure~\ref{fig:qualitative} confirms that QFoBG produces smooth, faithful Hessians consistent with high-sample ZoBG, while being orders of magnitude faster to compute.

\subsection{Trajectory optimization with CFoBG}
\label{sec:experiment2}
We evaluate the CFoBG estimator on trajectory optimization tasks, aiming to show that it inherits the best of both worlds: the unbiasedness of ZoBG at discontinuities, and the low variance of FoBG in smooth regimes.
DDP~\citep{li2004iterative, tassa2012synthesis} is a trajectory optimization algorithm that requires differentiable dynamics: $x_{t+1}=f(x_t, u_t)$.
At each iteration, the backward pass builds a local quadratic model of a value function from the Jacobian $\partial f/\partial u$.
When the dynamics are nonsmooth, that Jacobian can be undefined or non-informative, causing DDP to fail.
We circumvent this by replacing the true Jacobian with the one of the 
smoothed dynamics $f_p(x, u) = \mathbb{E}_{\omega \sim p}[f(x, u+\omega)]$ in the backward pass, while the forward pass still rolls out the true dynamics $f$.

\paragraph{Tasks.}
We consider three tasks spanning the two regimes of interest: a discontinuous environment (Platformer) and two smooth ones (Hopper variants).

\begin{wrapfigure}{r}{0.3\textwidth}
    \centering
    \vspace{2em}
    \includegraphics[width=1\linewidth, trim=50 30 130 110, clip]{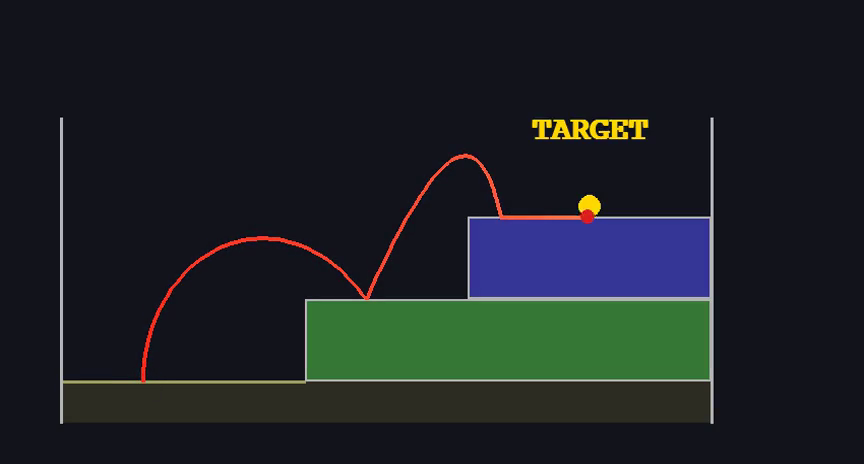}\\[2pt]
    \includegraphics[width=1\linewidth, trim=50 30 130 110, clip]{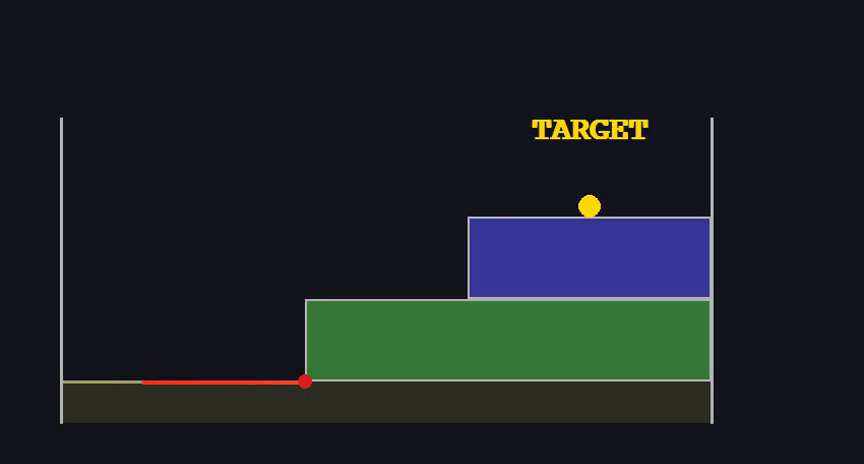}
    \caption{\textbf{2D Platformer.} \emph{Top:} ZoBG/CFoBG discover the jump and reach the target. \emph{Bottom:} FoBG never jumps and remains stuck at ground level.}
    \label{fig:rddp-traj}
\end{wrapfigure}
\begin{wrapfigure}{r}{0.23\linewidth}
    \centering
    \vspace{-2.5em}
    \newcommand{\imwidth}{0.47\linewidth}
    \setlength{\tabcolsep}{1pt}
    \begin{tabular}{cc}
        \includegraphics[width=\imwidth]{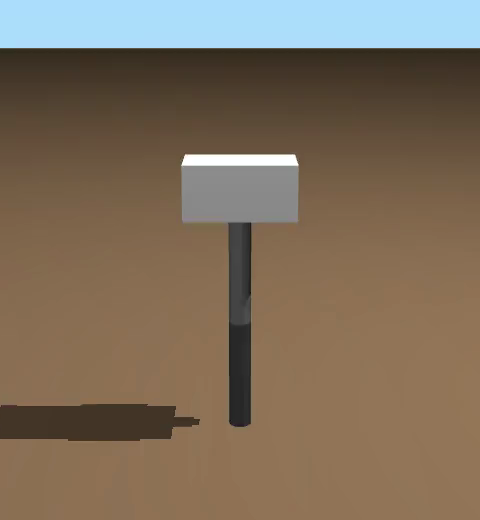} &
        \includegraphics[width=\imwidth]{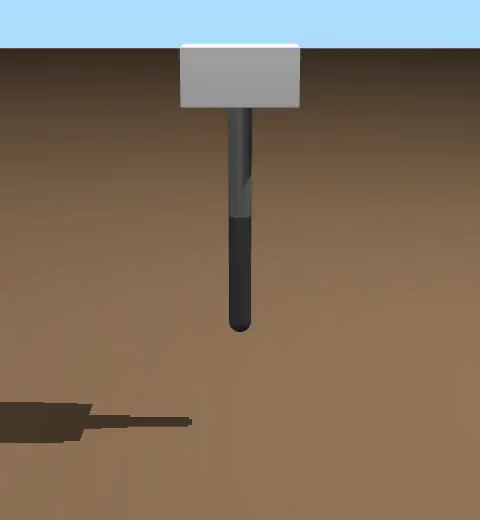} \\[0pt]
        \includegraphics[width=\imwidth]{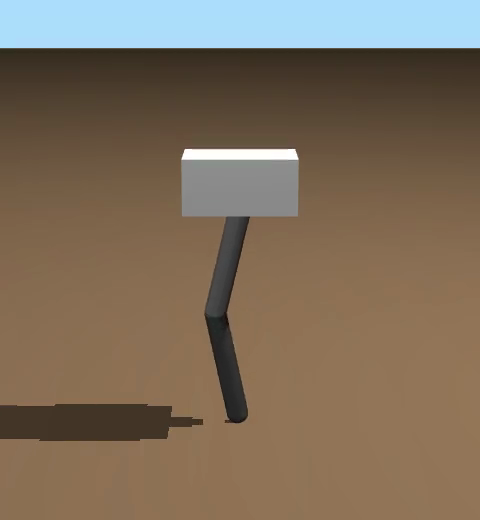} &
        \includegraphics[width=\imwidth]{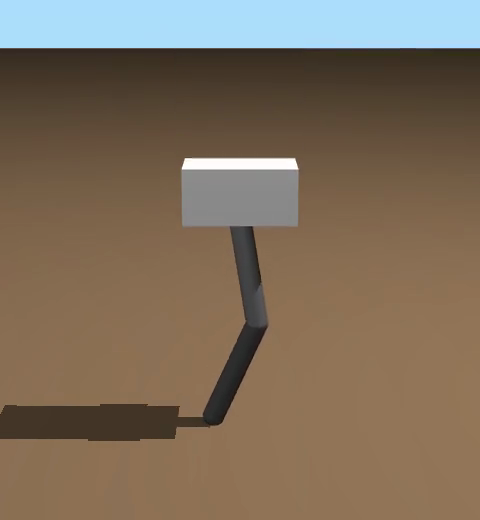} \\[0pt]
        \includegraphics[width=\imwidth]{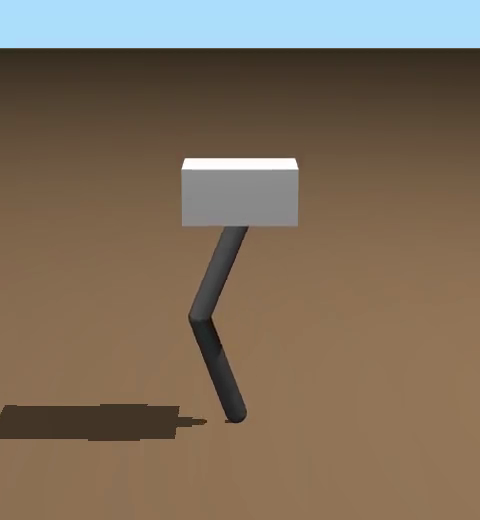} &
        \includegraphics[width=\imwidth]{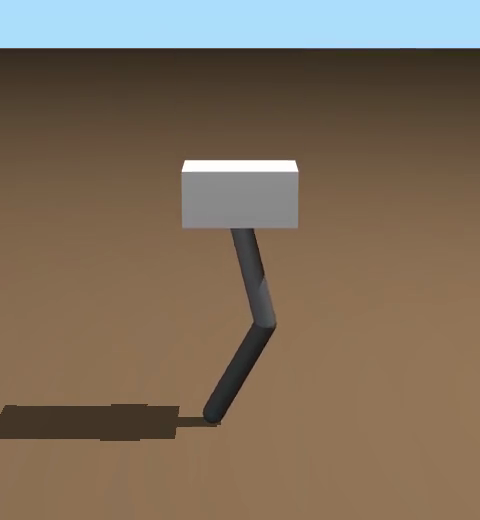} \\[0pt]
        \includegraphics[width=\imwidth]{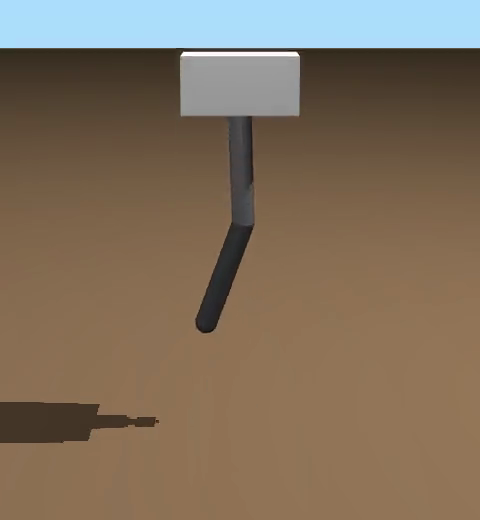} &
        \includegraphics[width=\imwidth]{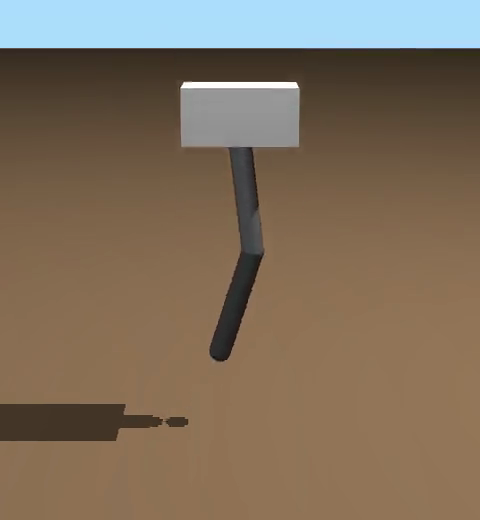}
    \end{tabular}
    \caption{Optimized trajectories on the Hopper tasks. \textbf{Left:} jump. 
    \textbf{Right:} land \& jump.}
    \label{fig:rddp-traj2}
    \vspace{-3em}
\end{wrapfigure}

\leavevmode\vspace{-\baselineskip}
\begin{itemize}
\item \textbf{2D platformer.}
A point mass must climb a two-step staircase to reach a target position (Figure~\ref{fig:rddp-traj}).
The state is $x = (p_x, p_y, v_x, v_y) \in \mathbb{R}^4$ and the control $u = (u_x, u_y) \in \mathbb{R}^2$ applies a horizontal force and a jump command respectively.
The jump is triggered by a hard threshold: when $u_y > 0.1$ and the agent is on the ground, a fixed vertical impulse is applied.
Additionally, the staircase steps are solid blocks whose vertical walls cause velocity reversals upon collision.
The agent must jump twice to reach the target, requiring the optimizer to discover the jump action despite the discontinuity.

\item \textbf{Hopper.} We follow \citet{leverasgingRS} and consider a hopper standing on a plane that must jump to a target altitude $z$, using MuJoCo~\citep{todorov2012mujoco} as simulator.
Since MuJoCo's soft-contact model yields continuous, differentiable dynamics, FoBG is unbiased here, allowing us to evaluate CFoBG's variance reduction against both ZoBG and FoBG in the smooth setting.
We also consider a harder variant, \textbf{land \& jump}, where the hopper starts in the air, must land on the ground, and then jump to the target altitude $z$ (Figure~\ref{fig:rddp-traj2}).
\end{itemize}

\paragraph{Estimators.}
At each backward step, we estimate $\partial f_p/\partial u$ using ZoBG, FoBG, and \textit{CFoBG} as defined in Sections~\ref{zobg}--\ref{sec:hybrid}.
The smoothing parameter $\sigma$ is annealed from $1$ to $0.01$ following~\citet{leverasgingRS}, and all stochastic estimators use $N=4$ antithetic samples per time step.
\paragraph{Variance measurement.}
\begin{wraptable}{r}{0.53\textwidth}
    \centering
    \small
    \vspace{-1em}
    \caption{\textbf{Optimization results.} Median trajectory loss over 400 random seeds, and variance AUC. \emph{Top:} Platformer: FoBG never discovers the jump ($\partial f/\partial u_y = 0$ a.e.). \emph{Bottom:} Hopper: CFoBG reduces variance by 3--4 orders of magnitude vs. ZoBG.}
    \label{tab:rddp}
    \begin{tabular}{ll cc}
    \toprule
    Task & Method & \makecell{Median\\trajectory loss} & \makecell{Variance\\AUC} \\
    \midrule
    \multirow{3}{*}{\small Platformer}
      & ZoBG   & $\mathbf{9.29}$  & $8.0{\times}10^{1}$ \\
      & FoBG   & $100.7$ & $0$ \\
      & \textit{CFoBG} & $\mathbf{9.29}$ & $8.0{\times}10^{1}$ \\
    \midrule
    \multirow{3}{*}{\small Hopper}
      & ZoBG   & $0.085$ & $9.05$ \\
      & FoBG   & $\mathbf{0.055}$ & $\mathbf{1.4{\times}10^{-3}}$ \\
      & \textit{CFoBG} & $\mathbf{0.056}$ & $\mathbf{2.6{\times}10^{-3}}$ \\
    \midrule
    \multirow{3}{*}{\shortstack[l]{\small Hopper\\ \small (land \&\\ jump)}}
      & ZoBG   & $0.153$ & $1.6{\times}10^{1}$ \\
      & FoBG   & $\mathbf{0.107}$ & $\mathbf{8.5{\times}10^{-4}}$ \\
      & \textit{CFoBG} & $\mathbf{0.105}$ & $\mathbf{1.8{\times}10^{-3}}$ \\
    \bottomrule
    \end{tabular}
\end{wraptable}
To measure the variance of the Jacobian estimator, we fix an optimized trajectory and, at each time step $t$ and smoothing level $\sigma$, compute the empirical variance of the Jacobian estimate over $400$ independent trials.
We summarize variance by the area under the mean-variance curve (AUC) over the annealing schedule (on a log $\sigma$ scale).
We refer the reader to Appendix~\ref{sec:plotvar} for additional variance plots.

\paragraph{Results.}

On the platformer (Table~\ref{tab:rddp}), since $\partial f/\partial u_y = 0$ almost everywhere due to the Heaviside jump trigger, FoBG never discovers the jump action and the agent remains stuck at ground level.
This is a direct instance of the bias identified in Theorem~\ref{thm:corrected-fobg}: the classical gradient fails to capture the discontinuity contribution entirely.
ZoBG and CFoBG both successfully reach the target by discovering the jump as they are unbiased.
On the hopper tasks (Table~\ref{tab:rddp}), where smooth dynamics make FoBG unbiased, CFoBG recovers FoBG-level performance, confirming it incurs little to no overhead in the smooth regime; both estimators outperform ZoBG in terms of trajectory loss and Jacobian estimator variance.
This positions CFoBG as a robust alternative to FoBG: unbiased under discontinuities, and competitive in the smooth setting.

\paragraph{Additional benchmarks.}
We further evaluate CFoBG on three contact-rich tasks from \citet{dodifferentiable}: planar pushing with soft contact, Coulomb friction with stick-slip transitions, and Tennis, a feedback-policy optimization problem.
Without knowing whether the problem is smooth or discontinuous, CFoBG is best or tied-best on every task, whereas the bias of FoBG makes it fail on Friction and Tennis, and the higher variance of ZoBG degrades it on soft Pushing (Appendix~\ref{app:suh}, \cref{tab:suh}).

\section{Conclusion}
\label{sec:ccl}
In this paper, we examined the limitations of first-order bundled gradients when applied to discontinuous problem data. Using generalized derivative calculus, we showed that standard first-order estimators exhibit bias because they omit the contributions of discontinuities, which appear as corrective surface integral terms.

To address this, we introduced unbiased gradient estimators adapted to the available structure of the problem. When discontinuity surfaces are accessible, our QFoBG estimator explicitly approximates these surface integrals to yield unbiased first-order smoothed gradients, as demonstrated in our 3D mesh collision detection experiments. For systems where isolating these surfaces is intractable, our \textit{Corrected FoBG} estimator uses a mixture of pointwise evaluation of the original function and its derivatives to reduce variance in the smooth regime. In the context of trajectory optimization of nonsmooth dynamical systems, this approach reduced estimator variance compared to zeroth-order baselines in the smooth regime while remaining unbiased near discontinuities.

Finally, while our analysis focuses on the randomized smoothing framework, the treatment of generalized derivatives and the use of first-order information for nonsmooth dynamics may have broader utility. These principles apply to other domains involving nonsmooth environments, such as first-order reinforcement learning (e.g., SHAC~\citep{xu2021accelerated}), where discontinuities often impact gradient quality and policy convergence.

\paragraph{Limitations and future work.}
First, CFoBG does not reduce variance at discontinuities, where it has the same asymptotic variance as ZoBG (\cref{prop:near-disc}).
Since gradients carry no information about the jump amplitude, it is unclear whether any first-order estimator can do better there, and characterizing this lower bound is an open question.
Second, using \cref{thm:corrected-fobg} directly, as QFoBG does, requires enumerable discontinuity surfaces. This is realistic for structured components such as collision detection, but likely intractable for full simulators, where surfaces multiply and cancel across time steps (\cref{sec:method}). Two directions remain open: locating discontinuities on the fly, or estimating their contributions without enumerating them explicitly.
Third, like all randomized smoothing estimators, CFoBG degrades in high dimensions. For neural policies, one can smooth in the action or state space of the simulator rather than in weight space and backpropagate through the network, which keeps the smoothing dimension small.
Finally, the same construction could benefit other methods: it could inject first-order information into sampling-based controllers such as MPPI without introducing bias, and it could correct the bias of first-order reinforcement learning under discontinuous dynamics.

\newpage
\subsection*{Acknowledgments}

This work was supported in part by the French government, under the management of the \textit{Agence Nationale de la Recherche} (ANR), as part of the ``France~2030'' program (grant ANR-23-IACL-0008, PR[AI]RIE-PSAI project; and grant ANR-22-EXOD-0006, PEPR~O2R--AS2 project), and under the PIQ program, managed by the \textit{Agence de Programme du Numérique}.
It also received support from the European Union through the ARTIFACT project (Grant Agreement No.~101165695) and the AGIMUS project (Grant Agreement No.~101070165).
The authors gratefully acknowledge the support and resources provided by the CLEPS infrastructure at Inria Paris.
The views and opinions expressed are those of the authors and do not necessarily reflect those of the funding agencies.

\paragraph{Competing interests.}
The authors declare no competing interests.

{
\bibliographystyle{plainnat}
\bibliography{ref}

\begin{thebibliography}{32}
\providecommand{\natexlab}[1]{#1}
\providecommand{\url}[1]{\texttt{#1}}
\expandafter\ifx\csname urlstyle\endcsname\relax
  \providecommand{\doi}[1]{doi: #1}\else
  \providecommand{\doi}{doi: \begingroup \urlstyle{rm}\Url}\fi

\bibitem[Bangaru et~al.(2021)Bangaru, Michel, Mu, Bernstein, Li, and Ragan{-}Kelley]{BangaruMichel2021DiscontinuousAutodiff}
Sai~Praveen Bangaru, Jesse Michel, Kevin Mu, Gilbert Bernstein, Tzu{-}Mao Li, and Jonathan Ragan{-}Kelley.
\newblock Systematically differentiating parametric discontinuities.
\newblock \emph{{ACM} Trans. Graph.}, 40\penalty0 (4):\penalty0 107:1--107:18, 2021.

\bibitem[Berthet et~al.(2020)Berthet, Blondel, Teboul, Cuturi, Vert, and Bach]{berthet2020learning}
Quentin Berthet, Mathieu Blondel, Olivier Teboul, Marco Cuturi, Jean{-}Philippe Vert, and Francis~R. Bach.
\newblock Learning with differentiable perturbed optimizers.
\newblock In \emph{Advances in Neural Information Processing Systems (NeurIPS)}, 2020.

\bibitem[Cohen et~al.(2019)Cohen, Rosenfeld, and Kolter]{cohen2019certifiedadversarialrobustnessrandomized}
Jeremy Cohen, Elan Rosenfeld, and J.~Zico Kolter.
\newblock Certified adversarial robustness via randomized smoothing.
\newblock In \emph{Proceedings of the 36th International Conference on Machine Learning, {ICML} 2019}, pages 1310--1320, 2019.

\bibitem[Dietz et~al.(2026)Dietz, Albrecht, Frison, Diehl, and Nurkanović]{dietz2026robustrigidbodyassembly}
Christian Dietz, Sebastian Albrecht, Gianluca Frison, Moritz Diehl, and Armin Nurkanović.
\newblock Robust rigid body assembly via contact-implicit optimal control with exact second-order derivatives, 2026.
\newblock URL \url{https://arxiv.org/abs/2601.22849}.

\bibitem[Duchi et~al.(2012)Duchi, Bartlett, and Wainwright]{duchi2012randomizedsmoothingstochasticoptimization}
John~C. Duchi, Peter~L. Bartlett, and Martin~J. Wainwright.
\newblock Randomized smoothing for stochastic optimization.
\newblock \emph{{SIAM} J. Optim.}, 22\penalty0 (2):\penalty0 674--701, 2012.

\bibitem[Fang et~al.(2020)Fang, Wang, Gou, and Lu]{suctionnet}
Hao-Shu Fang, Chenxi Wang, Minghao Gou, and Cewu Lu.
\newblock {GraspNet-1Billion}: A large-scale benchmark for general object grasping.
\newblock In \emph{CVPR}, 2020.

\bibitem[Freeman et~al.(2021)Freeman, Frey, Raichuk, Girgin, Mordatch, and Bachem]{brax}
C.~Daniel Freeman, Erik Frey, Anton Raichuk, Sertan Girgin, Igor Mordatch, and Olivier Bachem.
\newblock Brax - {A} differentiable physics engine for large scale rigid body simulation.
\newblock In \emph{Proceedings of the Neural Information Processing Systems Track on Datasets and Benchmarks}, 2021.

\bibitem[Ghadimi and Lan(2013)]{ghadimi2013}
Saeed Ghadimi and Guanghui Lan.
\newblock Stochastic first- and zeroth-order methods for nonconvex stochastic programming.
\newblock \emph{{SIAM} J. Optim.}, 23\penalty0 (4):\penalty0 2341--2368, 2013.

\bibitem[Golse(2010)]{golse}
François Golse.
\newblock \emph{Distributions, analyse de Fourier, équations aux dérivées partielles}.
\newblock École polytechnique, 2010.
\newblock ISBN 978-2-7302-1689-0.

\bibitem[Howell et~al.(2022{\natexlab{a}})Howell, {Le Cleac'h}, Brüdigam, Chen, Sun, Kolter, Schwager, and Manchester]{dojo}
Taylor~A. Howell, Simon {Le Cleac'h}, Jan Brüdigam, Qianzhong Chen, Jiankai Sun, J.~Zico Kolter, Mac Schwager, and Zachary Manchester.
\newblock Dojo: A differentiable physics engine for robotics.
\newblock \emph{arXiv preprint arXiv:2203.00806}, 2022{\natexlab{a}}.

\bibitem[Howell et~al.(2022{\natexlab{b}})Howell, Tracy, {Le Cleac'h}, and Manchester]{howell2023calipsodifferentiablesolvertrajectory}
Taylor~A. Howell, Kevin Tracy, Simon {Le Cleac'h}, and Zachary Manchester.
\newblock {CALIPSO:} {A} differentiable solver for trajectory optimization with conic and complementarity constraints.
\newblock In \emph{Robotics Research - The 20th International Symposium {ISRR} 2022}, pages 504--521, 2022{\natexlab{b}}.

\bibitem[{Le Lidec} et~al.(2022){Le Lidec}, Montaut, Schmid, Laptev, and Carpentier]{leverasgingRS}
Quentin {Le Lidec}, Louis Montaut, Cordelia Schmid, Ivan Laptev, and Justin Carpentier.
\newblock Leveraging randomized smoothing for optimal control of nonsmooth dynamical systems.
\newblock \emph{Nonlinear Analysis: Hybrid Systems}, 2022.

\bibitem[{Le Lidec} et~al.(2024){Le Lidec}, Montaut, de~Mont{-}Marin, and Carpentier]{lidec2024}
Quentin {Le Lidec}, Louis Montaut, Yann de~Mont{-}Marin, and Justin Carpentier.
\newblock End-to-end and highly-efficient differentiable simulation for robotics.
\newblock \emph{arXiv preprint arXiv:2409.07107}, 2024.

\bibitem[Lee et~al.(2018)Lee, Yu, and Yang]{Wonyeol2018}
Wonyeol Lee, Hangyeol Yu, and Hongseok Yang.
\newblock Reparameterization gradient for non-differentiable models.
\newblock In \emph{NeurIPS}, 2018.

\bibitem[Li et~al.(2018)Li, Aittala, Durand, and Lehtinen]{LiDMC}
Tzu{-}Mao Li, Miika Aittala, Fr{\'{e}}do Durand, and Jaakko Lehtinen.
\newblock Differentiable {Monte Carlo} ray tracing through edge sampling.
\newblock \emph{{ACM} Trans. Graph.}, 37\penalty0 (6):\penalty0 222, 2018.

\bibitem[Li and Todorov(2004)]{li2004iterative}
Weiwei Li and Emanuel Todorov.
\newblock Iterative linear quadratic regulator design for nonlinear biological movement systems.
\newblock In \emph{Proceedings of the First International Conference on Informatics in Control, Automation and Robotics (ICINCO)}, pages 222--229, 2004.

\bibitem[Liu et~al.(2020)Liu, Chen, Kailkhura, Zhang, Hero~III, and Varshney]{liu2020primer}
Sijia Liu, Pin-Yu Chen, Bhavya Kailkhura, Gaoyuan Zhang, Alfred~O Hero~III, and Pramod~K Varshney.
\newblock A primer on zeroth-order optimization in signal processing and machine learning: Principals, recent advances, and applications.
\newblock \emph{IEEE Signal Processing Magazine}, 37\penalty0 (5):\penalty0 43--54, 2020.

\bibitem[Michel et~al.(2024)Michel, Mu, Yang, Bangaru, Collins, Bernstein, Ragan{-}Kelley, Carbin, and Li]{michelDistributions}
Jesse Michel, Kevin Mu, Xuanda Yang, Sai~Praveen Bangaru, Elias~Rojas Collins, Gilbert Bernstein, Jonathan Ragan{-}Kelley, Michael Carbin, and Tzu{-}Mao Li.
\newblock Distributions for compositionally differentiating parametric discontinuities.
\newblock \emph{Proc. {ACM} Program. Lang.}, 8:\penalty0 893--922, 2024.

\bibitem[Montaut et~al.(2023)Montaut, {Le Lidec}, Bambade, Petr{\'{\i}}k, Sivic, and Carpentier]{louisRSdiffcoal}
Louis Montaut, Quentin {Le Lidec}, Antoine Bambade, Vladim{\'{\i}}r Petr{\'{\i}}k, Josef Sivic, and Justin Carpentier.
\newblock Differentiable collision detection: a randomized smoothing approach.
\newblock In \emph{{IEEE} International Conference on Robotics and Automation, {ICRA} 2023}, pages 3240--3246, 2023.

\bibitem[Nesterov(2011)]{nesterov2011random}
Yurii Nesterov.
\newblock Random gradient-free minimization of convex functions.
\newblock Technical report, Universit{\'e} Catholique de Louvain, Center for Operations Research and Econometrics (CORE), 2011.

\bibitem[Nurkanović et~al.(2023)Nurkanović, Frey, Pozharskiy, and Diehl]{armin}
Armin Nurkanović, Jonathan Frey, Anton Pozharskiy, and Moritz Diehl.
\newblock Finite elements with switch detection for direct optimal control of nonsmooth systems with set-valued step functions.
\newblock In \emph{62nd {IEEE} Conference on Decision and Control, {CDC} 2023, Singapore, December 13-15, 2023}, 2023.

\bibitem[Onoda et~al.(2026)Onoda, Parmas, Yaguchi, and Matsuo]{onoda2026does}
Ku~Onoda, Paavo Parmas, Manato Yaguchi, and Yutaka Matsuo.
\newblock Does {\textquotedblleft}do differentiable simulators give better policy gradients?{\textquotedblright} give better policy gradients?
\newblock In \emph{ICLR}, 2026.

\bibitem[Owen(2013)]{mcbook}
Art~B. Owen.
\newblock \emph{{Monte Carlo} theory, methods and examples}.
\newblock \url{https://artowen.su.domains/mc/}, 2013.

\bibitem[Rudin(1974)]{rudin1974functional}
W.~Rudin.
\newblock \emph{Functional Analysis}.
\newblock International series in pure and applied mathematics. McGraw-Hill, 1974.

\bibitem[Sinai(1970)]{sinai}
Yakov Sinai.
\newblock Dynamical systems with elastic reflections.
\newblock \emph{Russian Mathematical Surveys}, 25:\penalty0 137, 1970.

\bibitem[Suh et~al.(2022{\natexlab{a}})Suh, Pang, and Tedrake]{bundlegradient}
Hyung Ju~Terry Suh, Tao Pang, and Russ Tedrake.
\newblock Bundled gradients through contact via randomized smoothing.
\newblock \emph{{IEEE} Robotics and Automation Letters}, 7\penalty0 (2):\penalty0 4000--4007, 2022{\natexlab{a}}.

\bibitem[Suh et~al.(2022{\natexlab{b}})Suh, Simchowitz, Zhang, and Tedrake]{dodifferentiable}
Hyung Ju~Terry Suh, Max Simchowitz, Kaiqing Zhang, and Russ Tedrake.
\newblock Do differentiable simulators give better policy gradients?
\newblock In \emph{International Conference on Machine Learning, {ICML} 2022}, Proceedings of Machine Learning Research, pages 20668--20696, 2022{\natexlab{b}}.

\bibitem[Tassa et~al.(2012)Tassa, Erez, and Todorov]{tassa2012synthesis}
Yuval Tassa, Tom Erez, and Emanuel Todorov.
\newblock Synthesis and stabilization of complex behaviors through online trajectory optimization.
\newblock In \emph{2012 IEEE/RSJ International Conference on Intelligent Robots and Systems (IROS)}, pages 4906--4913, 2012.

\bibitem[Todorov et~al.(2012)Todorov, Erez, and Tassa]{todorov2012mujoco}
Emanuel Todorov, Tom Erez, and Yuval Tassa.
\newblock {MuJoCo}: {A} physics engine for model-based control.
\newblock In \emph{{IEEE/RSJ} International Conference on Intelligent Robots and Systems, {IROS} 2012}, pages 5026--5033, 2012.

\bibitem[Werling et~al.(2021)Werling, Omens, Lee, Exarchos, and Liu]{werling2021}
Keenon Werling, Dalton Omens, Jeongseok Lee, Ioannis Exarchos, and C.~Karen Liu.
\newblock Fast and feature-complete differentiable physics for articulated rigid bodies with contact.
\newblock In \emph{Proceedings of Robotics: Science and Systems (RSS)}, 2021.

\bibitem[Williams(1992)]{williams1992simple}
Ronald~J. Williams.
\newblock Simple statistical gradient-following algorithms for connectionist reinforcement learning.
\newblock \emph{Machine Learning}, 8:\penalty0 229--256, 1992.

\bibitem[Xu et~al.(2022)Xu, Makoviychuk, Narang, Ramos, Matusik, Garg, and Macklin]{xu2021accelerated}
Jie Xu, Viktor Makoviychuk, Yashraj Narang, Fabio Ramos, Wojciech Matusik, Animesh Garg, and Miles Macklin.
\newblock Accelerated policy learning with parallel differentiable simulation.
\newblock In \emph{The Tenth International Conference on Learning Representations ({ICLR} 2022)}, 2022.

\end{thebibliography}
}
\newpage
\appendix

\section{Proofs for Section~\ref{sec:experiment1}}
\label{A4}
\paragraph{Setting.}
We assume that $A$ has nonempty interior and that $v_1,\ldots,v_K$ are its distinct vertices; this is no loss of generality, since $\sigma_A$ only depends on the extreme points of $A$, and non-extreme points can be discarded.
Each region $R_i$ is then the normal cone of $A$ at $v_i$, a closed polyhedral cone with nonempty interior.
The regions $R_i$ cover $\mathbb{R}^3$, $\nabla\sigma_A = v_i$ on the interior of $R_i$, and the discontinuities of $\nabla\sigma_A$ therefore lie in the union of the boundaries $\Sigma_{ij}$ between pairs of regions.

\paragraph{Discontinuity surfaces.}
For $i \neq j$, the regions $R_i$ and $R_j$ share the boundary
\begin{equation}
\Sigma_{ij} = \{ x \in \mathbb{R}^3 \mid \langle v_i, x \rangle = \langle v_j, x \rangle \geq \langle v_k, x \rangle \ \forall k \}.
\end{equation}

\begin{lemma}\label{lem:edges}
Let $i \neq j$ and $P := (v_i - v_j)^\perp$. Then:
\begin{enumerate}
\item[(i)] $\Sigma_{ij}$ is a cone contained in the plane $P$;
\item[(ii)] if $[v_i, v_j]$ is not an edge of $A$, then $\Sigma_{ij}$ has zero surface measure.
\end{enumerate}
\end{lemma}

\begin{proof}
(i) Every $x \in \Sigma_{ij}$ satisfies $\langle v_i - v_j, x\rangle = 0$, hence $\Sigma_{ij} \subset P$. Moreover, the conditions defining $\Sigma_{ij}$ are invariant under $x \mapsto \lambda x$ for any $\lambda > 0$, so $\Sigma_{ij}$ is a cone.

(ii) Let $x \in \Sigma_{ij}\setminus\{0\}$, and let $F(x) = \argmax_{y\in A}\langle y, x\rangle$.
Since $x \neq 0$, $F(x)$ is a proper face of $A$, i.e., a vertex, an edge, or a facet.
It contains the two distinct vertices $v_i$ and $v_j$, so it is not a vertex, and it is not an edge, since the only edge that could contain both is $[v_i, v_j]$, which is not an edge by assumption.
Hence $F(x)$ is a facet of $A$, i.e., a polygon having $v_i$ and $v_j$ among its vertices; it therefore has at least one other vertex $v_k$, $k \notin \{i,j\}$, which does not lie on the line through $v_i$ and $v_j$.
As $v_i$ and $v_k$ both maximize $\langle \cdot, x\rangle$ over $A$, we have $\langle v_i - v_k, x\rangle = 0$, so $x$ belongs to $L_k := (v_i - v_j)^\perp \cap (v_i - v_k)^\perp$.
Since $v_i - v_j$ and $v_i - v_k$ are linearly independent, $L_k$ is a line.
Consequently,
\begin{equation}
\Sigma_{ij} \subseteq \{0\} \cup \bigcup_{k \notin \{i,j\}} L_k,
\end{equation}
which is a finite union of lines and therefore has zero surface measure.
\end{proof}

By \cref{lem:edges}(ii), only the edges of $A$ contribute to the sum in~\eqref{eq:smoothed_hessian}.

\begin{lemma}\label{lem:cone}
Let $[v_i, v_j]$ be an edge of $A$, and let $F_1$ and $F_2$ be the two facets of $A$ containing it, with outward unit normals $m_1$ and $m_2$. Then
\begin{equation}
\Sigma_{ij} = \cone(m_1, m_2) := \{\alpha\, m_1 + \beta\, m_2 : \alpha, \beta \ge 0\}.
\end{equation}
\end{lemma}

\begin{proof}
For $r \in \{1, 2\}$, let $c_r = \max_{y \in A}\langle m_r, y\rangle$, so that $F_r = A \cap \{y : \langle m_r, y\rangle = c_r\}$.
Since $v_i \in F_r$, we have $\langle m_r, v_i\rangle = c_r$, hence for every vertex $v_k$ of $A$:
\begin{equation}\label{eq:facet-signs}
v_k \in F_r \;\Rightarrow\; \langle m_r, v_i - v_k\rangle = 0,
\qquad
v_k \notin F_r \;\Rightarrow\; \langle m_r, v_i - v_k\rangle > 0.
\end{equation}
In particular, $v_j \in F_r$ gives $m_r \in P = (v_i - v_j)^\perp$.
Moreover, $m_1$ and $m_2$ are linearly independent: $m_1 \neq m_2$ since $F_1 \neq F_2$, and if $m_2 = -m_1$, then $v_i \in F_1 \cap F_2$ gives $c_2 = -c_1$, so that $A \subset \{y : c_1 \le \langle m_1, y\rangle \le c_1\}$ would be contained in a plane, contradicting the nonempty interior of $A$.
As $\dim P = 2$, $(m_1, m_2)$ is therefore a basis of $P$.

\textit{($\supseteq$)} Let $x = \alpha m_1 + \beta m_2$ with $\alpha, \beta \ge 0$.
Then $x \in P$, so $\langle v_i - v_j, x\rangle = 0$, and by~\eqref{eq:facet-signs}, for every $k$,
$\langle v_i - v_k, x \rangle = \alpha \langle m_1, v_i - v_k \rangle + \beta \langle m_2, v_i - v_k \rangle \ge 0$.
Hence $x \in \Sigma_{ij}$.

\textit{($\subseteq$)} Let $x \in \Sigma_{ij}$. By \cref{lem:edges}(i), $x \in P$, so $x = \alpha m_1 + \beta m_2$ for some $\alpha, \beta \in \mathbb{R}$.
Since $F_1 \cap F_2 = [v_i, v_j]$ and $F_1$ has at least three vertices, there exists a vertex $v_k \in F_1 \setminus F_2$.
By~\eqref{eq:facet-signs}, $\langle m_1, v_i - v_k\rangle = 0$ and $\langle m_2, v_i - v_k\rangle > 0$, so
$0 \le \langle v_i - v_k, x\rangle = \beta\, \langle m_2, v_i - v_k\rangle$
yields $\beta \ge 0$.
Exchanging the roles of $F_1$ and $F_2$, a vertex $v_\ell \in F_2 \setminus F_1$ yields $\alpha \ge 0$.
\end{proof}

\paragraph{Triangulated meshes.}
In practice, meshes are triangulated, so a facet of $A$ may be split into several coplanar triangles.
An edge shared by two coplanar triangles is not an edge of $A$; by \cref{lem:edges}(ii), it does not contribute to~\eqref{eq:smoothed_hessian} and can be skipped.

\paragraph{Jump and normal.}
Across $\Sigma_{ij}$, the gradient jumps by $[\nabla \sigma_A]_{ij} = v_i - v_j$, and since $\Sigma_{ij} \subset (v_i - v_j)^\perp$, the unit normal to $\Sigma_{ij}$ is $n_{ij} = (v_i - v_j)/\|v_i - v_j\|$.

\paragraph{Evaluation of $I_{ij}(x)$.}
We parameterize $\Sigma_{ij}$ in polar coordinates: let $(e_1, e_2)$ be the orthonormal basis of $P = (v_i - v_j)^\perp$ obtained by Gram--Schmidt on $(m_1, m_2)$, and $\theta_{ij} = \arccos\langle m_1, m_2 \rangle$. Writing $z = s\, u(\theta)$ with $u(\theta) = \cos\theta\, e_1 + \sin\theta\, e_2$, $s > 0$, $\theta \in [0, \theta_{ij}]$:
\begin{equation}\label{eq:Iij_decomp}
  I_{ij}(x)= \int_0^{\theta_{ij}}\int_0^\infty p_\sigma(s\, u(\theta) - x)\, s\, ds\, d\theta.
\end{equation}

\textit{Radial integral (closed form).}
Decomposing $\|su - x\|^2 = (s-a)^2 + r^2$ with $a = u^\top x$, $r^2 = \|x\|^2 - a^2$:
\begin{equation}\label{eq:radial}
  \int_0^\infty p_\sigma(su - x)\, s\, ds= (2\pi\sigma^2)^{-3/2}\, e^{-r^2/(2\sigma^2)}\Bigl[\sigma^2 e^{-a^2/(2\sigma^2)}+ a\sigma\sqrt{2\pi}\,\Phi(a/\sigma)\Bigr],
\end{equation}
where $\Phi$ is the standard normal CDF.

\textit{Angular integral (numerical quadrature).} The remaining one-dimensional integral over $\theta \in [0, \theta_{ij}]$ does not admit a closed form in general. We evaluate it numerically using Gauss--Legendre quadrature, which achieves high accuracy for smooth integrands with a small number of quadrature points.

\section{Proofs for Section~\ref{sec:hybrid}}
\label{A2}
\paragraph{Setting.}
We write $\omega = \sigma u$ with $u \sim \mathcal{N}(0, I_n)$, and assume that $f$ and $\nabla f$ have at most polynomial growth, so that all expectations below are finite.
Let $x\in\mathbb{R}^n$ be a fixed point.
For a random vector $X$, $\|X\|_2 := \mathbb{E}[\|X\|^2]^{1/2}$ and $\mathrm{Var}(X) := \mathbb{E}\|X - \mathbb{E}X\|^2$.
We use the antithetic first- and zeroth-order samples
\begin{equation}
a(\omega) := \frac{\nabla f(x+\omega) + \nabla f(x-\omega)}{2},
\qquad
z(\omega) := \frac{\omega\,\bigl(f(x+\omega) - f(x-\omega)\bigr)}{2\sigma^2},
\end{equation}
with $a_k := a(\omega_k)$ and $z_k := z(\omega_k)$, so that $\widehat{g}^{\mathrm{smooth}}$ and the antithetic ZoBG estimator are the means of the $a_k$ and of the $z_k$.
We write $\widehat{g}_{-k}$ and $\widehat{g}_{-j,-k}$ for the means of the $a_i$ over $i \neq k$ and over $i \notin \{j,k\}$.
Finally, $\mathbb{E}[uu^\top] = I_n$, and for any random vector $w$ independent of $u$,
\begin{equation}\label{eq:isometry}
\bigl\|(I_n - uu^\top)\, w\bigr\|_2 = \sqrt{n+1}\, \|w\|_2 .
\end{equation}

\begin{proposition}[Unbiasedness]\label{prop:cfobg-unbiased}
For every $\sigma > 0$ and $N \ge 2$, $\mathbb{E}\bigl[\widehat{\nabla}_{\mathrm{CFoBG}} f_p(x)\bigr] = \nabla f_p(x)$.
\end{proposition}

\begin{proof}
Since each $a_i$ appears in $N-1$ leave-one-out means and $\omega_k\omega_k^\top/\sigma^2 = u_k u_k^\top$, \eqref{eq:split} rewrites as
\begin{equation}\label{eq:Yk}
\widehat{\nabla}_{\mathrm{CFoBG}} f_p(x) = \frac{1}{N}\sum_{k=1}^N Y_k,
\qquad
Y_k := z_k + (I_n - u_k u_k^\top)\, \widehat{g}_{-k}.
\end{equation}
By the ZoBG identity~\eqref{eq:zobg} and the symmetry of $p$, $\mathbb{E}[z(\omega)] = \nabla f_p(x)$. Since $\widehat{g}_{-k}$ is independent of $u_k$ and $\mathbb{E}[I_n - uu^\top] = 0$, we get $\mathbb{E}[Y_k] = \nabla f_p(x)$ conditionally on $(\omega_i)_{i\neq k}$, hence the result.
\end{proof}

\paragraph{Variance.}
We now bound the variance of CFoBG. If the $Y_k$ in~\eqref{eq:Yk} were i.i.d., this variance would simply be $\mathrm{Var}(Y_k)/N$.
This is not quite the case: although each $Y_k$ is unbiased, for $j \neq k$ the sample $Y_j$ depends on $\omega_k$ through $\widehat{g}_{-j}$, so $Y_j$ and $Y_k$ are correlated.
The following lemma shows that these correlations are weak, because $\omega_k$ enters $\widehat{g}_{-j}$ with weight $1/(N-1)$: the variance still decreases as $1/N$, with a slightly larger constant.
 
\begin{lemma}\label{lem:loo-sums}
Let $N \ge 3$, $\mathbb{E}[\alpha(\omega)] = 0$, and $V_k := \alpha(\omega_k) + (I_n - u_k u_k^\top)\, \widehat{g}_{-k}$. With $v := \|V_k\|_2$ and $\delta := \|a_k - \widehat{g}_{-j,-k}\|_2$,
\begin{equation}
\mathbb{E}\Bigl\|\frac{1}{N}\sum_{k} V_k\Bigr\|^2 \le \frac{v^2 + \sqrt{n+1}\; v\, \delta}{N}.
\end{equation}
\end{lemma}
 
\begin{proof}
Expanding the square, the diagonal terms give $v^2/N$, and it remains to bound the correlations $\mathbb{E}[V_k^\top V_j]$ for $j \neq k$.
Let $\widetilde{V}_j$ be $V_j$ with $\widehat{g}_{-j}$ replaced by $\widehat{g}_{-j,-k}$, so that $\widetilde{V}_j$ no longer depends on $\omega_k$. As in \cref{prop:cfobg-unbiased}, $V_k$ has zero mean given $(\omega_i)_{i\neq k}$, hence $\mathbb{E}[V_k^\top \widetilde{V}_j] = 0$.
The remainder $V_j - \widetilde{V}_j = (I_n - u_j u_j^\top)(a_k - \widehat{g}_{-j,-k})/(N-1)$ has norm $\sqrt{n+1}\,\delta/(N-1)$ by~\eqref{eq:isometry}, and Cauchy--Schwarz concludes.
\end{proof}
 
We apply this lemma away from discontinuities, where CFoBG improves on ZoBG, and on a discontinuity, where both estimators behave alike.
 
\begin{proposition}[Variance away from discontinuities]\label{prop:cfobg-var}
Assume that $f$ is $\mathcal{C}^3$ on a ball $B(x, d)$ that meets no discontinuity surface $\Sigma_i$, and $N \ge 3$. Then, as $\sigma \to 0$,
\begin{equation}
\mathrm{Var}\bigl(\widehat{\nabla}^{\,\mathrm{anti}}_{\mathrm{ZoBG}} f_p(x)\bigr) = \frac{(n+1)\,\|\nabla f(x)\|^2 + O(\sigma^2)}{N},
\qquad
\mathrm{Var}\bigl(\widehat{\nabla}_{\mathrm{CFoBG}} f_p(x)\bigr) = O\Bigl(\frac{\sigma^4}{N}\Bigr).
\end{equation}
\end{proposition}

\begin{proof}
\textit{Step 1: local approximations.}
We first compare $a$ and $z$ with their values for the linearization of $f$ at $x$.
When $\|\omega\| < d$, a Taylor expansion of $\nabla f$ gives $\nabla f(x \pm \omega) = \nabla f(x) \pm D^2 f(x)\,\omega + O(\|\omega\|^2)$; the first-order terms cancel in $a$, so $a(\omega) - \nabla f(x) = O(\sigma^2\|u\|^2)$.
Similarly, expanding $f$ to third order, the even-order terms cancel in $f(x+\omega) - f(x-\omega) = 2\,\omega^\top \nabla f(x) + O(\|\omega\|^3)$, so $z(\omega) - uu^\top \nabla f(x) = O(\sigma^2\|u\|^4)$.
The event $\|\omega\| \ge d$ has probability $O(e^{-d^2/(4\sigma^2)})$, so by polynomial growth its contribution is negligible. Hence, in $\|\cdot\|_2$,
\begin{equation}\label{eq:taylor}
a(\omega) = \nabla f(x) + O(\sigma^2),\qquad z(\omega) = uu^\top \nabla f(x) + O(\sigma^2).
\end{equation}
Taking expectations in the second estimate, with $\mathbb{E}[z] = \nabla f_p(x)$ and $\mathbb{E}[uu^\top] = I_n$, also gives $\nabla f_p(x) = \nabla f(x) + O(\sigma^2)$.

\textit{Step 2: ZoBG.}
The $z_k$ are i.i.d., so the variance is $\mathbb{E}\|z - \nabla f_p(x)\|^2 / N$.
By Step 1, $z - \nabla f_p(x) = (uu^\top - I_n)\,\nabla f(x) + O(\sigma^2)$, and the first term has squared norm $(n+1)\,\|\nabla f(x)\|^2$ by~\eqref{eq:isometry}.

\textit{Step 3: CFoBG.}
We apply \cref{lem:loo-sums} with $\alpha := z - \nabla f_p(x)$, which has zero mean, so that $V_k = Y_k - \nabla f_p(x)$ and the error of CFoBG is the mean of the $V_k$. It remains to show that $v$ and $\delta$ are $O(\sigma^2)$.
Substituting the estimates of Step 1 for $z_k$ and $\nabla f_p(x)$ in~\eqref{eq:Yk} gives
\begin{equation}
V_k = (I_n - u_k u_k^\top)\bigl(\widehat{g}_{-k} - \nabla f(x)\bigr) + O(\sigma^2).
\end{equation}
Here $\widehat{g}_{-k} - \nabla f(x)$ is a mean of terms $a_i - \nabla f(x) = O(\sigma^2)$, and it is independent of $u_k$, so the first term is $O(\sigma^2)$ by~\eqref{eq:isometry}. Hence $v = O(\sigma^2)$.
Likewise, $\delta \le \|a_k - \nabla f(x)\|_2 + \|\widehat{g}_{-j,-k} - \nabla f(x)\|_2 = O(\sigma^2)$, and \cref{lem:loo-sums} concludes.
\end{proof}
 
\begin{proposition}[Variance at a discontinuity]\label{prop:near-disc}
Let $x$ lie on a single $\mathcal{C}^1$ discontinuity surface with unit normal $\vec{n}$, across which $f$ jumps by $J$ in the direction of $\vec{n}$, and let $N \ge 3$.
Then, as $\sigma \to 0$, $N\sigma^2$ times the variance of both the antithetic ZoBG and the CFoBG estimators converges to $\kappa_n J^2$, with $\kappa_n := \frac{n}{4} - \frac{1}{2\pi} > 0$.
\end{proposition}
 
\begin{proof}
\textit{ZoBG.} For almost every $u$, $x + \sigma u$ and $x - \sigma u$ lie on opposite sides of the surface for small $\sigma$, so $\sigma z(\sigma u) \to \frac{J}{2}\,\mathrm{sgn}(\vec{n}^\top u)\, u$.
By dominated convergence, $\mathbb{E}\|\sigma z\|^2 \to nJ^2/4$ and $\sigma\,\mathbb{E}[z] \to J\vec{n}/\sqrt{2\pi}$, so $N\sigma^2\,\mathrm{Var} \to \kappa_n J^2$.
 
\textit{CFoBG.} By~\eqref{eq:Yk}, CFoBG equals ZoBG plus $B := \frac{1}{N}\sum_k (I_n - u_k u_k^\top)\,\widehat{g}_{-k}$, and \cref{lem:loo-sums} with $\alpha = 0$ gives $\mathbb{E}[B] = 0$ and $\|B\|_2 = O(1/\sqrt{N})$ uniformly in $\sigma$.
The two standard deviations thus differ by $O(1/\sqrt{N})$, which vanishes after multiplication by $\sigma\sqrt{N}$.
\end{proof}

\paragraph{Fallback when the gradient vanishes.}
Finally, if $\nabla f$ vanishes almost everywhere, then $\widehat{g}_{-k} = 0$ and $Y_k = z_k$ in~\eqref{eq:Yk}: CFoBG coincides with the antithetic ZoBG estimator.

\label{A3}

\section{Bias of the AoBG estimator}
\label{app:aobg}

\begin{figure}[ht]
  \centering
  \includegraphics[width=1\textwidth]{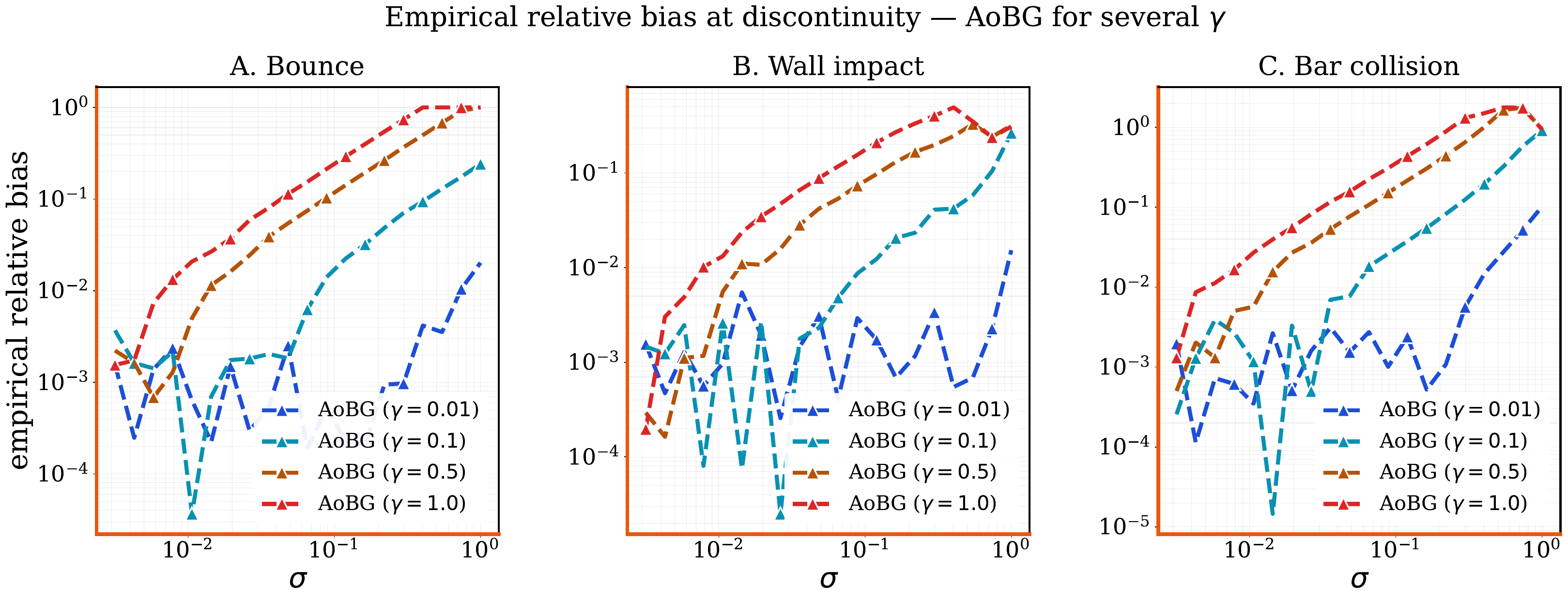}
  \caption{Empirical relative bias at a discontinuity point for AoBG with several values of $\gamma$.}
  \label{fig:aobg_bias}
\end{figure}

\Cref{fig:aobg_bias} illustrates the empirical relative bias of the AoBG estimator from \citet{dodifferentiable} around a given discontinuity point on several scenarios, as a function of $\sigma$, with several values of its hyperparameter $\gamma$. The bias decreases with $\sigma$ and reaches the noise level at $\approx 10^{-3}$.
As $\gamma$ decreases, the bias decreases as AoBG converges to the zero-order estimator (ZoBG).

\newpage
\section{Variance results from Section~\ref{sec:experiment2}}
\label{sec:plotvar}

\begin{figure}[ht]
    \centering
    \includegraphics[width=0.9\linewidth]{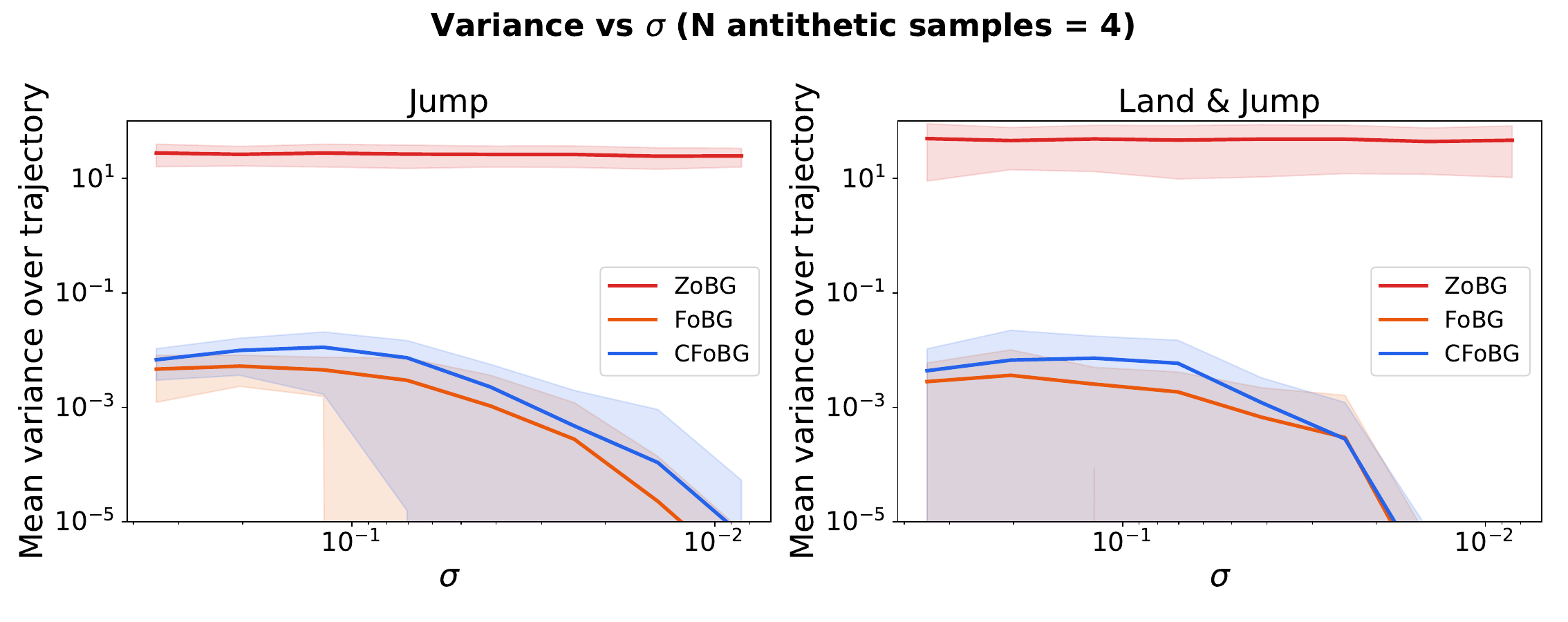}
    \caption{Mean variance of the control Jacobian estimator, averaged over trajectory steps, as a function of the smoothing parameter $\sigma$ on the MuJoCo hopper \textit{Jump} (left) and \textit{Land \& Jump} (right) tasks. Each estimator uses $N=4$ antithetic sample pairs. Shaded bands denote $\pm 1$ standard deviation across trajectory steps. ZoBG (\textcolor{red}{red}) exhibits $\sigma$-independent variance, consistent with its $\mathcal{O}(\|\nabla f\|^2 / N)$ rate. The variances of the FoBG (\textcolor{orange}{orange}) and CFoBG (\textcolor{blue}{blue}) estimators decrease as $\sigma \to 0$, reflecting the $\mathcal{O}(\sigma^4 / N)$ smooth regime.}
    \label{fig:appD:sigma}
\end{figure}

\begin{figure}[ht]
    \centering
    \includegraphics[width=0.9\linewidth]{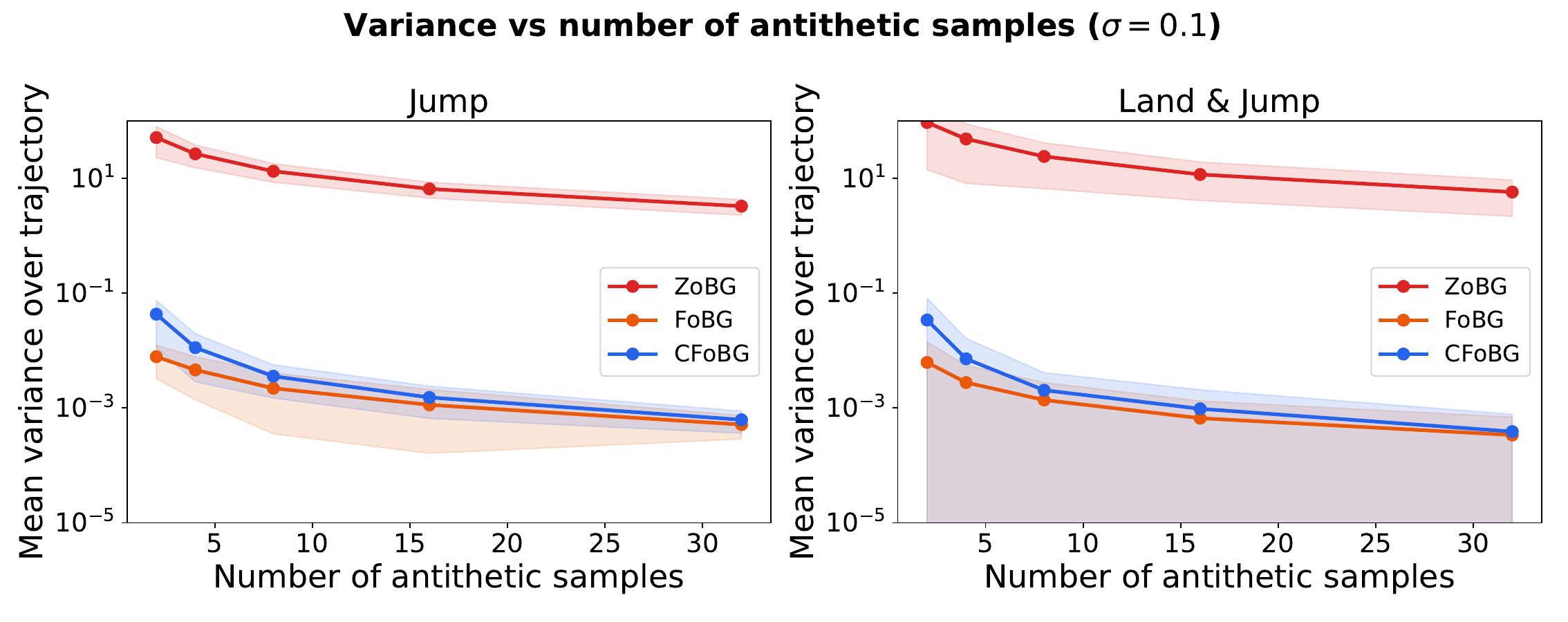}
    \caption{Mean variance of the control Jacobian estimator as a function of the number of antithetic sample pairs $N$, at $\sigma = 0.1$, on the \textit{Jump} (left) and \textit{Land \& Jump} (right) hopper tasks. 
    The FoBG and CFoBG estimators achieve variance 3 to 4 orders of magnitude lower than ZoBG at all values of $N$. In other words, ZoBG would require on the order of $10^3$ to $10^4$ samples to match the variance attained by FoBG or CFoBG with only $N=4$.}
    \label{fig:appD:samples}
\end{figure}

\Cref{fig:appD:sigma,fig:appD:samples} show the mean variance of the control Jacobian estimator on the \textit{Jump} and \textit{Land \& Jump} tasks from \Cref{sec:experiment2}, as functions of the smoothing parameter $\sigma$ and number of antithetic sample pairs $N$ respectively.

\begin{figure}
    \centering
    \includegraphics[width=0.7\linewidth]{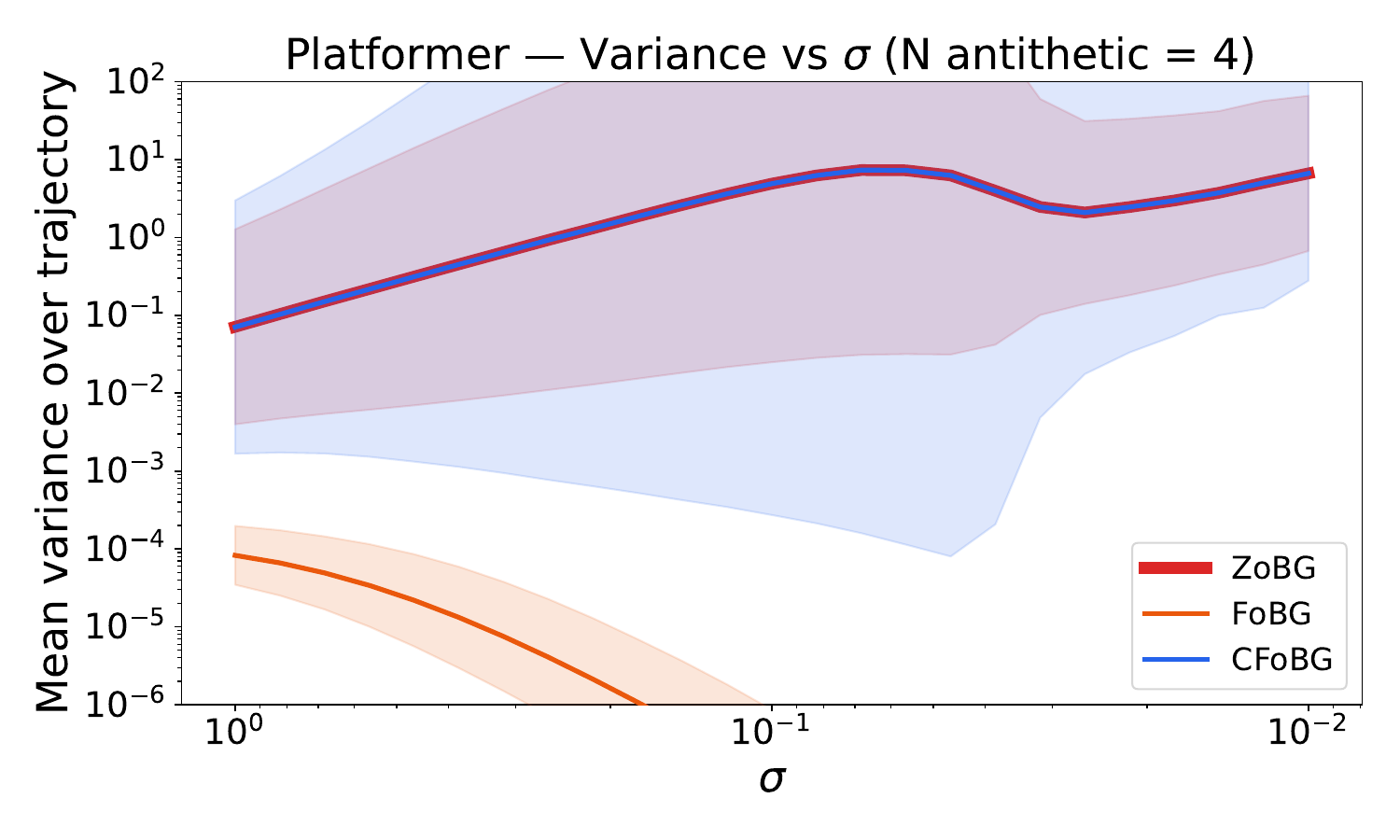}
    \caption{Mean variance of the control Jacobian estimator vs $\sigma$ on the \textit{Platformer} task ($N=4$ antithetic samples).}
    \label{fig:appD:platformer}
\end{figure}

\Cref{fig:appD:platformer} shows the mean variance of the control Jacobian on the \textit{Platformer} task.
The major variance contribution here is the discontinuity of $f$ with respect to $u$. Hence, the ZoBG and CFoBG estimators are virtually the same and have the same variance. FoBG has low variance but is biased, which leads to inefficient optimization.

\section{Additional benchmarks}
\label{app:suh}

We use three tasks from the benchmark suite of \citet{dodifferentiable}: planar pushing with a soft-contact model with low contact stiffness; Coulomb friction with stick-slip transitions; and Tennis, a policy-optimization problem.
We follow their hyperparameters and protocol and use antithetic sampling for all estimators.
\Cref{tab:suh} reports the final cost, as the median and interquartile range over 100 seeds.

\begin{table}[ht]
\centering
\small
\setlength{\tabcolsep}{4pt}
\caption{Final cost on tasks from \citet{dodifferentiable}: median [Q25, Q75] over 100 seeds.}
\label{tab:suh}
\begin{tabular}{lcccc}
\toprule
Task & ZoBG & FoBG & AoBG & CFoBG (ours) \\
\midrule
Tennis & \textbf{3.211} [3.208, 3.213] & 5.576 [5.576, 5.576] & \textbf{3.211} [3.208, 3.213] & \textbf{3.211} [3.208, 3.213] \\
Friction & 8.858 [8.855, 8.860] & 9.081 [9.080, 9.086] & 8.858 [8.855, 8.860] & \textbf{8.853} [8.850, 8.857] \\
Pushing (soft ; N=4) & 7.064 [7.060, 7.070] & \textbf{7.028} [7.028, 7.028] & 7.064 [7.060, 7.070] & \textbf{7.028} [7.028, 7.028] \\
Pushing (soft ; N=100) & \textbf{7.029} [7.029, 7.029] & \textbf{7.028} [7.028, 7.028] & \textbf{7.029} [7.029, 7.029] & \textbf{7.028} [7.028, 7.028] \\
\bottomrule
\end{tabular}
\end{table}


\end{document}